\documentclass[10pt,twocolumn,letterpaper]{article}

\usepackage[pagenumbers]{cvpr} 

\usepackage{array,tabularx,multirow}


\usepackage{placeins,float,needspace}

\definecolor{cvprblue}{rgb}{0.21,0.49,0.74}
\usepackage[breaklinks,colorlinks,allcolors=cvprblue]{hyperref}

\title{BrainCARVE: Visual-Semantic Knowledge-Grounded Multimodal Relational Learning for Unpaired Brain Decoding}
\author{Wenjie Cai$^{1}$ \qquad Yuezhe Yang$^{2}$ \qquad Zhaowen Liu$^{1}$\thanks{Corresponding author.}\\[3pt]
$^{1}$Northwestern Polytechnical University \qquad $^{2}$The University of Sydney\\[3pt]
{\small\ttfamily wenjie.cai@mail.nwpu.edu.cn, yangyuezhe@gmail.com, zhaowenliu@nwpu.edu.cn}}

\hypersetup{
  pdftitle={BrainCARVE: Visual-Semantic Knowledge-Grounded Multimodal Relational Learning for Unpaired Brain Decoding},
  pdfauthor={Wenjie Cai, Yuezhe Yang, Zhaowen Liu}
}
\makeatletter
\patchcmd{\@maketitle}{\vspace*{24pt}}{\vspace*{12pt}}{}{}
\makeatother
\begin{document}
\maketitle

\begin{abstract}
Decoding visual information from brain activity is a fundamental challenge at the intersection of neuroscience and artificial intelligence. Although electroencephalography (EEG), magnetoencephalography (MEG), and functional magnetic resonance imaging (fMRI) offer complementary perspectives on visual processing, their heterogeneous signals and lack of cross-modal sample correspondence hinder joint learning of visually aligned representations and shared semantics. To address this challenge, we propose \textbf{BrainCARVE}, a unified brain visual decoding framework that bridges shared visual-semantic knowledge and modality-specific neural evidence. BrainCARVE integrates modality-specific brain-visual alignment with shared semantic knowledge derived from visual and linguistic concept relationships. Guided by this knowledge, Knowledge-Guided Neural Attention (KNA) employs global and sample-adaptive semantic queries to extract concept-level neural evidence. A Relational Semantic Transformer (RST) further integrates semantic relationships with neural concept support through brain-conditioned interactions, capturing semantic commonalities and distinctions across modalities. Extensive experiments on EEG, MEG, and fMRI benchmarks demonstrate that BrainCARVE achieves state-of-the-art performance in image retrieval, captioning, and reconstruction, with a 32.5\% relative improvement in average Top-1 retrieval accuracy.
\end{abstract}

\begin{figure}[t]
    \centering
    \includegraphics[width=0.85\columnwidth]
        {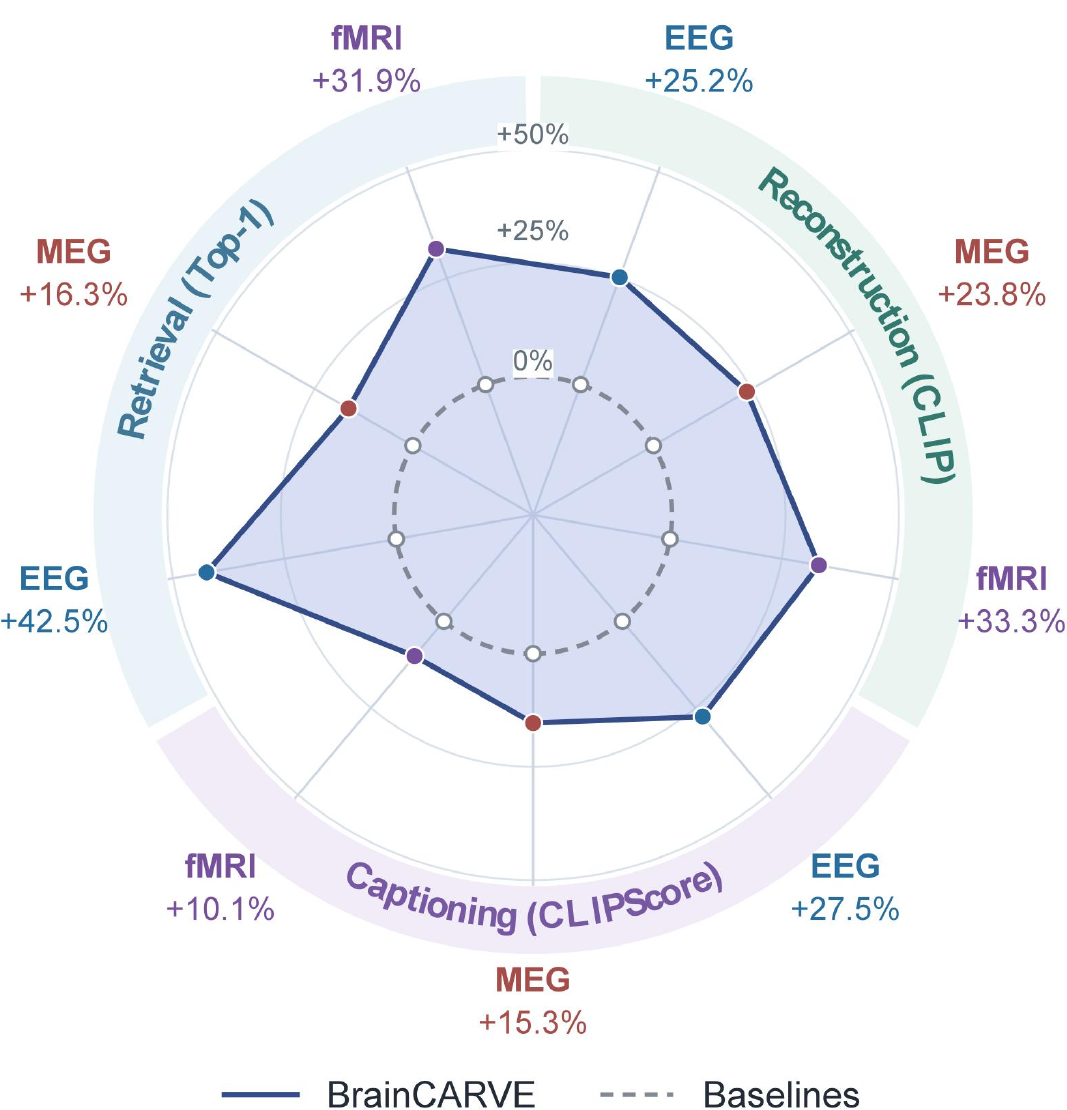}
\caption{\textbf{Multimodal visual decoding gains of BrainCARVE.}
The radar chart shows relative gains across EEG, MEG, and fMRI over
VisualEEG for retrieval (Top-1) and BrainFLORA for reconstruction (CLIP)
and captioning (CLIPScore).}
    \label{fig:teaser}
\end{figure}

\section{Introduction}
\label{sec:intro}

Human visual perception relies on distributed neural activity that encodes and integrates information from complex visual scenes~\cite{hebart2020revealing,du2025human,liu2026linguistic}. Understanding how visual information is represented in the brain remains a fundamental challenge in cognitive neuroscience and holds considerable promise for advancing brain-computer interfaces (BCIs)~\cite{li2025brainflora,liu2026linguistic}. Bridging neural activity and computational visual representations provides an effective avenue for understanding human visual cognition and decoding perceived visual content~\cite{scotti2024mindeye2,gao2026cinebrain}.

Recent advances in neural representation learning, pretrained visual models, and contrastive learning have driven significant progress in brain visual decoding~\cite{song2024decoding,scotti2024mindeye2,liu2026linguistic}. By learning effective neural encoders and aligning brain activity with visual representations, existing methods have achieved promising decoding performance across EEG, MEG, and fMRI. Beyond individual modalities, recent studies have explored joint learning across heterogeneous brain signals. BrainFLORA~\cite{li2025brainflora} combines modality-specific encoders with a shared mixture of experts, while Ferrante et al.~\cite{ferrante2025towards} align different neural modalities in a common visual space. Related studies further investigate unified representation learning across diverse brain recordings~\cite{xiao2026brainomni,guo2026brain,tang2026one}. These advances highlight the importance of both effective brain-visual representations and cross-modal knowledge sharing for multimodal visual decoding.

Despite this progress, joint visual decoding from heterogeneous and unpaired neural modalities remains challenging. EEG, MEG, and fMRI exhibit distinct signal characteristics, making it difficult to learn effective visual representations across different neural inputs~\cite{gifford2022large,hebart2023things}. Moreover, the lack of sample-level correspondence across modalities complicates collaborative learning from their complementary neural information. Visual concepts and their visual-linguistic relationships offer a shared semantic reference~\cite{hebart2020revealing,kriegeskorte2008representational,cichy2016similarity}. However, the neural evidence associated with these concepts varies across samples and modalities~\cite{cichy2016similarity,vafaei2026brain}. Consequently, effective multimodal decoding requires not only reliable brain-visual representations but also a mechanism that relates shared semantic knowledge to sample-specific neural evidence. This motivates a unified approach that combines visual representation learning with brain-conditioned semantic interactions to capture both commonalities and distinctions across modalities.

To address these challenges, we propose \textbf{BrainCARVE}, a unified brain visual decoding framework that bridges shared visual-semantic knowledge and modality-specific neural evidence across EEG, MEG, and fMRI (Fig.~\ref{fig:architecture}). BrainCARVE establishes visually aligned neural representations through a unified encoding design with modality-specific adaptations, providing a strong representation foundation for each brain modality. Building on these representations, we construct \textit{Multimodal Aligned Semantic Knowledge (MASK)} from visual and linguistic concept relationships to support shared semantic learning. \textit{Knowledge-Guided Neural Attention (KNA)} employs global and sample-adaptive semantic queries to extract concept-level evidence from neural features. This evidence is further integrated with semantic relationships through a \textit{Relational Semantic Transformer (RST)}, which models brain-conditioned concept interactions to capture semantic commonalities and distinctions across modalities. Together, these components enable collaborative learning from unpaired neural modalities and support image retrieval, captioning, and reconstruction, with consistent improvements across all three modalities and tasks, as shown in Fig.~\ref{fig:teaser}.

In summary, our contributions are as follows:
\begin{itemize}
    \item We propose \textbf{BrainCARVE}, a unified brain visual decoding framework that integrates brain-visual representation learning with shared semantic relational learning for collaborative decoding across heterogeneous and unpaired EEG, MEG, and fMRI.

    \item We introduce a knowledge-guided, brain-conditioned semantic learning mechanism integrating \textit{MASK}, \textit{KNA}, and \textit{RST}, which combines structured visual-semantic knowledge with sample-specific neural evidence to capture semantic commonalities and distinctions across modalities.

    \item Extensive experiments demonstrate that BrainCARVE effectively adapts to diverse downstream visual decoding tasks and achieves state-of-the-art performance across EEG, MEG, and fMRI benchmarks, highlighting the effectiveness of collaborative semantic learning.
\end{itemize}

\section{Related Work}
\label{sec:related_work}

\subsection{Brain Visual Decoding}

Decoding visual information from brain activity has become an important research direction at the intersection of neuroscience and artificial intelligence. Advances in neural representation learning and pretrained visual models have substantially improved visual decoding across EEG, MEG, and fMRI. On the one hand, modality-specific neural encoders learn mappings between brain activity and visual representations. NICE~\cite{song2024decoding} employs contrastive learning for EEG-image alignment, while ATM~\cite{li2024visual} combines neural encoding with visual alignment and guided image generation. Benchetrit et al.~\cite{benchetrit2024brain} explore visual decoding from MEG, and MindEye2~\cite{scotti2024mindeye2} develops shared-subject models for fMRI-to-image reconstruction. On the other hand, visual representation design plays an important role in guiding neural decoding. UBP~\cite{wu2025bridging} and VisualEEG~\cite{liu2026leveraging} employ blurring strategies to improve brain-visual alignment. ViEEG~\cite{liu2025vieeg} incorporates hierarchical visual cues, while VINDEX~\cite{xia2025exploring} investigates different pretrained visual feature spaces. Together, these works highlight the complementary roles of neural encoding and visual representation design in brain visual decoding.

\subsection{Visual Semantic Representations}

Visual semantic representations provide a foundation for understanding the relationships among visual objects and concepts. Research on human and machine concept representations has revealed structured similarities among natural objects~\cite{hebart2020revealing,du2025human}. CoCoG~\cite{wei2024cocog} further employs human concept embeddings for controllable visual generation. Such semantic knowledge has also been applied to brain visual decoding. BraVL~\cite{du2023decoding} jointly learns brain, visual, and linguistic representations, while BVSA~\cite{liu2026linguistic} leverages linguistic priors to guide brain-visual alignment. Mind-SA~\cite{chen2025bridging} adapts semantic guidance to neural responses, and Vafaei et al.~\cite{vafaei2026brain} align pretrained semantic vectors with neural representations. This line of work is complemented by studies on representational similarity~\cite{kriegeskorte2008representational,cichy2016similarity} that investigate the relational structure of visual representations across neural and computational systems, providing a foundation for connecting structured visual knowledge with brain activity.

\subsection{Multimodal Neural Representation Learning}

Multimodal neural representation learning aims to capture shared information across heterogeneous brain signals. EEG, MEG, and fMRI provide complementary measurements of neural activity, motivating the development of unified learning frameworks. NeuroBind~\cite{yang2024neurobind} aligns heterogeneous neural signals with pretrained vision-language representations, while BrainOmni~\cite{xiao2026brainomni} unifies EEG and MEG through neural tokenization and self-supervised pretraining. Brain-OF~\cite{guo2026brain} further develops a unified foundation model for EEG, MEG, and fMRI using shared and modality-specific experts. For brain visual decoding, Ferrante et al.~\cite{ferrante2025towards} learn a shared visual embedding space to support decoding, encoding, and modality conversion across the three modalities. BrainFLORA~\cite{li2025brainflora} combines modality-specific neural encoders with a shared mixture of experts for joint visual decoding. Bratrix~\cite{feng2025unveiling} introduces language-anchored semantic alignment and uncertainty-aware learning through single-modality pretraining and multimodal fine-tuning. Despite these advances, the interaction between shared visual concept relations and sample-specific neural evidence remains less explored in multimodal learning. In our study, motivated by the structured relationships among visual concepts, we integrate modality-specific brain-visual representations with neural-conditioned semantic interactions for joint EEG, MEG, and fMRI visual decoding without requiring cross-modal sample pairing.

\begin{figure*}[t]
\centering
\includegraphics[width=\textwidth]{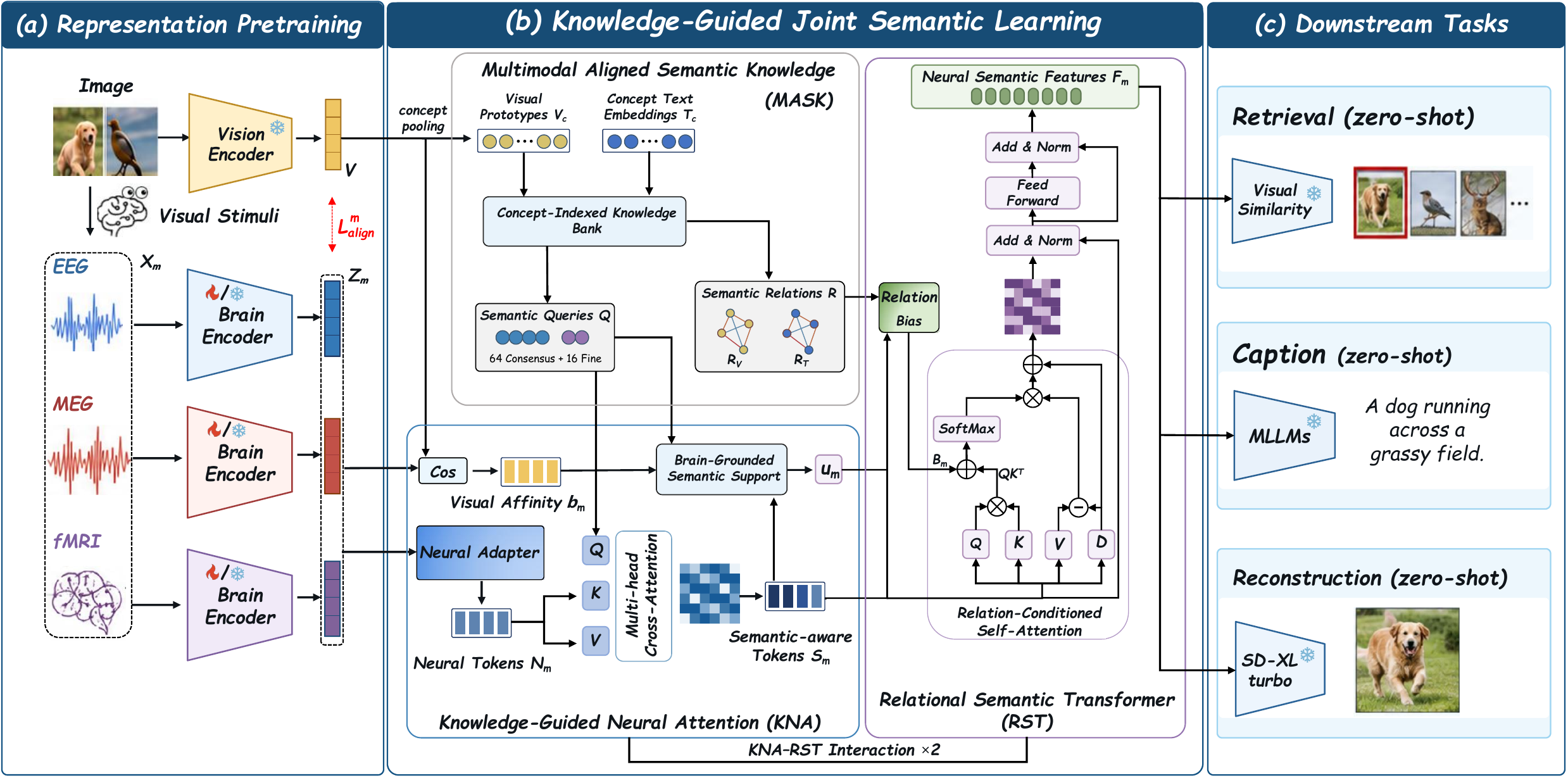}
\caption{Overview of the BrainCARVE Framework. Our framework consists of three parts:
(a) Modality-specific Representation Pretraining,
(b) Knowledge-guided Joint Semantic Learning, and
(c) Downstream Visual Decoding.
Specifically, (b) comprises shared visual-language concept knowledge construction (MASK), knowledge-guided neural attention (KNA), and a relational semantic transformer (RST), enabling shared semantic learning with brain-conditioned interactions across unpaired EEG, MEG, and fMRI.
The learned representations support image retrieval, captioning, and reconstruction.}
\label{fig:architecture}
\end{figure*}

\section{Method}
\label{sec:method}

In this work, we propose \textbf{BrainCARVE}, a unified brain visual decoding framework that learns shared visual-semantic representations across heterogeneous and unpaired EEG, MEG, and fMRI, as illustrated in Fig.~\ref{fig:architecture}. To address neural heterogeneity, BrainCARVE first learns specialized representations via independent brain-visual alignment. To bridge unpaired modalities, we introduce \textit{Multimodal Aligned Semantic Knowledge (MASK)}, providing shared concept queries and semantic relations. To ground these queries in noisy brain signals, \textit{Knowledge-Guided Neural Attention (KNA)} extracts modality-specific features and estimates concept-wise neural support. Finally, to adapt static relations to sample-specific evidence, \textit{Relational Semantic Transformer (RST)} integrates shared priors with neural support to capture semantic commonalities and distinctions.

\noindent\textbf{Problem Formulation.}
Let $\mathcal{M}=\{\mathrm{EEG},\mathrm{MEG},\mathrm{fMRI}\}$ denote the set of neural modalities. For each modality $m\in\mathcal{M}$, we define a dataset $\mathcal{D}_m=\{(X_{m,i},I_{m,i})\}_{i=1}^{N_m}$, where $X_{m,i}$ denotes a neural recording and $I_{m,i}$ its corresponding visual stimulus (we omit the sample index $i$ below for brevity). 
While neural-image pairs are available within each modality, no sample-level correspondence is required across neural modalities. Our objective is to learn shared visual-semantic representations by combining common semantic knowledge with modality-specific neural evidence. The learned representations enable collaborative learning across modalities and independent visual decoding at inference.

\subsection{Modality-Specific Representation Pretraining}

To learn visual representations from heterogeneous neural signals, BrainCARVE adopts a unified neural encoding design with modality-specific adaptations. For EEG and MEG, we introduce Temporal-Conditioned Spatial Convolution (TCSC) to capture time-varying spatial dependencies. Specifically, TCSC dynamically combines low-rank spatial kernels based on segment-wise neural statistics, followed by a residual MLP for global representation learning. For fMRI, a conditional low-rank voxel mixer and residual MLP are employed to encode high-dimensional voxel responses.

We align the resulting neural representations with visual features extracted by a frozen InternViT-L28 encoder $F_v$, which uses the 28th-layer representations of InternViT-6B~\cite{chen2024internvl}:

\begin{equation}
\begin{aligned}
z_m &= \operatorname{Norm}(E_m(X_m)),\\
v_m &= F_v(I_m), \quad
y_m = \operatorname{Norm}(P_m(v_m)),
\end{aligned}
\label{eq:visual_alignment}
\end{equation}
where $E_m$ and $P_m$ denote the modality-specific neural encoder and visual projector, respectively. Here, $v_m\in\mathbb{R}^{3200}$ and $z_m,y_m\in\mathbb{R}^{1024}$. Each encoder-projector pair is independently optimized using a symmetric InfoNCE~\cite{oord2018representation} loss for bidirectional brain-visual alignment. After pretraining, the encoders and visual projectors are frozen, providing global representations $z_m$, intermediate encoder features $f_m$, and visual references for subsequent joint semantic learning.

\subsection{Knowledge-Guided Neural Semantic Learning}

Building on the pretrained representations, we introduce \textit{Multimodal Aligned Semantic Knowledge (MASK)} to connect unpaired neural modalities through shared visual-semantic concepts. Constructed exclusively from training data, MASK associates InternViT-L28 visual prototypes with CLIP~\cite{radford2021learning} text embeddings of training concepts. We cluster training concepts into 64 consensus entries to establish shared semantic references. For each neural sample, we compute visual affinities $b_m$ between $z_m$ and the training concept prototypes projected through the frozen $P_m$. Based on these affinities and concept neighborhoods, we adaptively retrieve 16 fine entries from the training concept library. The selected entries are mapped into semantic queries:
\begin{equation}
Q_m=\operatorname{LN}
\left(\bar V_m W_V+\bar T_m W_T+E_{\mathrm{type}}\right),
\label{eq:semantic_queries}
\end{equation}
where $\bar V_m$ and $\bar T_m$ denote the normalized visual and textual representations of the selected entries, $W_V$ and $W_T$ are learnable projection matrices, and $E_{\mathrm{type}}$ denotes learnable embeddings distinguishing consensus and fine queries. The resulting $Q_m\in\mathbb{R}^{80\times256}$ contains 64 consensus and 16 sample-adaptive fine queries. Pairwise cosine similarities of the corresponding visual and textual concept embeddings define the relation matrices $R_m^V$ and $R_m^T$, respectively.

The resulting semantic queries guide neural evidence extraction through \textit{Knowledge-Guided Neural Attention (KNA)}. A modality-specific adapter transforms the pretrained features $(z_m,f_m)$ into 16 neural tokens $N_m$. KNA combines the original knowledge queries with the current semantic state and reads neural information through multi-head cross-attention, followed by feed-forward refinement:
\begin{equation}
\begin{aligned}
S_m^{\mathrm{att}} &= S_m+\operatorname{MCA}(\tilde Q_m,\bar N_m,\bar N_m),\\
S_m' &= S_m^{\mathrm{att}}+\operatorname{FFN}(\operatorname{LN}(S_m^{\mathrm{att}})),
\end{aligned}
\label{eq:kna_update}
\end{equation}
where $\tilde Q_m=\operatorname{LN}_q(S_m)+W_{\mathrm{id}}\operatorname{LN}_q(Q_m)$ with a learnable weight $W_{\mathrm{id}}$, and $\bar N_m=\operatorname{LN}_n(N_m)$, with $S_m$ initialized as $Q_m$. 
Here, $\operatorname{MCA}(Q,K,V)$ denotes multi-head cross-attention. 
The updated features encode neural evidence associated with each semantic query. We further estimate brain-grounded semantic support by combining query-specific feature changes with the pretrained visual affinities $b_m$:
\begin{equation}
\begin{aligned}
\Delta_m &= \operatorname{LN}_e(S_m')-\operatorname{LN}_e(Q_m),\\
u_m &= f_u([\Delta_m;S_m';b_m]),
\end{aligned}
\label{eq:semantic_support}
\end{equation}
where the modality-shared MLP $f_u$ predicts an unnormalized support score for each query. These semantic features and support scores guide subsequent brain-conditioned relational learning.

\begin{table*}[!tp]
\centering
\fontsize{7.5}{9.0}\selectfont
\setlength{\tabcolsep}{1.2pt}
\renewcommand{\arraystretch}{1.12}

\caption{\textbf{Quantitative comparison of image retrieval.}
Top-1 accuracy (\%) is reported for 2-way, 4-way, and 10-way retrieval, and Top-1/Top-5 for 200-way retrieval (100-way for fMRI), under a joint cross-subject setting. Best results are in bold.}

\label{tab:retrieval}

\begin{tabular*}{\textwidth}{
@{\extracolsep{\fill}}
l
ccccc
!{\hspace{5pt}}
ccccc
!{\hspace{5pt}}
ccccc
@{}
}
\toprule[0.8pt]

& \multicolumn{5}{c}{\textbf{THINGS-EEG}}
& \multicolumn{5}{c}{\textbf{THINGS-MEG}}
& \multicolumn{5}{c}{\textbf{THINGS-fMRI}} \\

\cmidrule[0.3pt](l{2pt}r{2pt}){2-6}
\cmidrule[0.3pt](l{2pt}r{2pt}){7-11}
\cmidrule[0.3pt](l{2pt}r{2pt}){12-16}

\textbf{Method}
& \shortstack{2-way\\Top-1}
& \shortstack{4-way\\Top-1}
& \shortstack{10-way\\Top-1}
& \shortstack{200-way\\Top-1}
& \shortstack{200-way\\Top-5}
& \shortstack{2-way\\Top-1}
& \shortstack{4-way\\Top-1}
& \shortstack{10-way\\Top-1}
& \shortstack{200-way\\Top-1}
& \shortstack{200-way\\Top-5}
& \shortstack{2-way\\Top-1}
& \shortstack{4-way\\Top-1}
& \shortstack{10-way\\Top-1}
& \shortstack{100-way\\Top-1}
& \shortstack{100-way\\Top-5} \\

\midrule[0.45pt]

NICE~\cite{song2024decoding}
& 90.1 & 77.2 & 57.2 & 13.8 & 35.8
& 60.6 & 39.6 & 20.9 & 2.5 & 7.9
& 87.0 & 74.7 & 55.0 & 22.0 & 51.0 \\

EEGNetV4~\cite{lawhern2018eegnet}
& 88.2 & 77.1 & 59.1 & 12.2 & 35.9
& 71.1 & 48.6 & 29.4 & 3.9 & 11.9
& 86.0 & 74.7 & 55.3 & 18.0 & 44.7 \\

B.D.~\cite{benchetrit2024brain}
& 90.1 & 76.9 & 55.9 & 12.5 & 34.2
& 62.1 & 35.5 & 17.6 & 1.9 & 6.5
& 72.7 & 58.3 & 38.0 & 6.7 & 26.0 \\

MindEyeV2~\cite{scotti2024mindeye2}
& 90.3 & 79.9 & 64.3 & 17.4 & 43.7
& 64.3 & 40.3 & 20.4 & 2.1 & 8.4
& 92.0 & 80.3 & 64.3 & 21.3 & 60.3 \\

UMBRAE~\cite{xia2024umbrae}
& 66.5 & 42.0 & 21.9 & 2.9 & 10.0
& 61.8 & 35.5 & 16.6 & 2.0 & 6.5
& 85.7 & 70.7 & 50.7 & 16.7 & 42.7 \\

ATM-S~\cite{li2024visual}
& 93.4 & 83.7 & 68.6 & 19.7 & 48.6
& 77.0 & 59.3 & 38.9 & 6.3 & 20.1
& 92.7 & 81.7 & 65.3 & 24.0 & 55.3 \\

CognitionCapturer~\cite{zhang2025cognitioncapturer}
& 92.9 & 84.0 & 67.9 & 20.5 & 50.7
& 67.9 & 47.6 & 23.6 & 2.4 & 10.4
& 86.7 & 73.0 & 55.3 & 20.7 & 48.0 \\

MindBridge~\cite{wang2024mindbridge}
& 89.1 & 75.4 & 57.5 & 15.0 & 39.2
& 64.9 & 40.1 & 20.1 & 1.9 & 7.4
& 88.3 & 73.3 & 55.7 & 16.7 & 54.3 \\

WAVE~\cite{wang2024decoding}
& 89.4 & 75.9 & 58.8 & 15.0 & 39.1
& 67.5 & 44.8 & 24.0 & 3.0 & 11.4
& 88.7 & 71.7 & 52.3 & 20.3 & 45.3 \\

MB2C~\cite{wei2024mb2c}
& 85.2 & 70.3 & 49.7 & 10.2 & 29.9
& 61.8 & 33.3 & 17.0 & 1.3 & 5.5
& 84.7 & 69.0 & 49.7 & 18.7 & 42.3 \\

BrainFLORA~\cite{li2025brainflora}
& 95.1 & 87.2 & 73.8 & 25.4 & 56.7
& 82.4 & 69.8 & 46.1 & 8.3 & 28.0
& 90.3 & 81.7 & 63.7 & 24.7 & 53.3 \\

UBP~\cite{wu2025bridging}
& 98.1 & 94.2 & 83.6 & 40.1 & 72.7
& 87.9 & 75.5 & 61.5 & 17.5 & 39.0
& 92.3 & 85.7 & 70.3 & 35.0 & 66.0 \\

BVSA~\cite{liu2026linguistic}
& 98.2 & 93.8 & 86.0 & 43.7 & 77.4
& 89.9 & 79.1 & 60.4 & 20.5 & 43.6
& 94.0 & 90.3 & 75.0 & 36.7 & 72.3 \\

VisualEEG~\cite{liu2026leveraging}
& 98.1 & 95.3 & 89.3 & 51.8 & 82.2
& 93.2 & 85.6 & 72.2 & 30.6 & 56.8
& 96.6 & 92.7 & 84.0 & 41.7 & 81.3 \\

\textbf{BrainCARVE(Ours)}
& \textbf{99.4} & \textbf{98.6}
& \textbf{96.1} & \textbf{73.8} & \textbf{94.4}
& \textbf{95.4} & \textbf{88.9}
& \textbf{76.6} & \textbf{35.6} & \textbf{63.0}
& \textbf{98.0} & \textbf{94.3}
& \textbf{85.7} & \textbf{55.0} & \textbf{87.3} \\

\toprule[0.8pt]
\end{tabular*}
\end{table*}

\begin{table}[!t]
\centering
\caption{\textbf{Quantitative comparison of image caption.}
Results are evaluated across EEG, MEG, and fMRI
under a joint cross-subject setting.
Best results are in bold.}
\label{tab:caption}

\fontsize{8.5}{9.5}\selectfont
\setlength{\tabcolsep}{3pt}
\renewcommand{\arraystretch}{0.95}

\begin{tabular*}{\columnwidth}{
@{\extracolsep{\fill}}
llccc@{}
}
\toprule

\textbf{Dataset} & \textbf{Method}
& CLIPScore$\uparrow$
& PAC-S$\uparrow$
& FLEUR$\uparrow$ \\

\midrule

\multirow{2}{*}{THINGS-EEG}
& BrainFLORA
& 38.9 & 49.0 & 5.7 \\

& \textbf{Ours}
& \textbf{49.6}
& \textbf{61.8}
& \textbf{21.2} \\

\midrule

\multirow{2}{*}{THINGS-MEG}
& BrainFLORA
& 41.8 & 49.5 & 5.3 \\

& \textbf{Ours}
& \textbf{48.2}
& \textbf{59.7}
& \textbf{16.5} \\

\midrule

\multirow{2}{*}{THINGS-fMRI}
& BrainFLORA
& 45.7 & 55.7 & 10.5 \\

& \textbf{Ours}
& \textbf{50.3}
& \textbf{60.5}
& \textbf{18.5} \\

\bottomrule
\end{tabular*}
\end{table}

\subsection{Brain-Conditioned Relational Learning}

Visual and textual concept relations provide shared semantic knowledge, while neural evidence varies across samples and modalities. We introduce a \textit{Relational Semantic Transformer (RST)} to adapt semantic interactions based on the neural evidence extracted by KNA. Given the semantic features $S_m'$ and support scores $u_m$, RST combines shared concept relations with brain-conditioned differences to construct a relation bias for self-attention:
\begin{equation}
\begin{aligned}
B_m &= 2\tanh\left(
f_B([R_m^T;R_m^V;\Delta u_m;\Delta S_m'])
\right),\\
\mathcal A_m &= \operatorname{Softmax}
\left(\frac{Q_RK_R^\top}{\sqrt{d_h}}+B_m\right),
\end{aligned}
\label{eq:relation_attention}
\end{equation}
where $\Delta u_m$ and $\Delta S_m'$ denote pairwise differences in neural support and projected semantic features, respectively. 
$Q_R$ and $K_R$ are projected from $S_m'$, and $B_m$ provides a relation bias for each attention head. Based on the resulting attention, RST integrates relation-weighted semantic information with differences between each concept and its attended neighbors:
\begin{equation}
O_m=\operatorname{Merge}
\left(\mathcal A_mV_R+D_R-\mathcal A_mD_R\right),
\label{eq:differential_value}
\end{equation}
where $V_R$ and $D_R$ are learned projections of the normalized semantic features, and $\operatorname{Merge}$ denotes multi-head concatenation and output projection. The semantic representations are further refined through neural-conditioned residual gates:
\begin{equation}
\begin{aligned}
H_m &= S_m'+\gamma_A\odot O_m,\\
\hat S_m &= H_m+
\gamma_F\odot\operatorname{FFN}(\operatorname{LN}(H_m)),
\end{aligned}
\label{eq:relational_update}
\end{equation}
where $\gamma_A$ and $\gamma_F$ are predicted from semantic features, attention-weighted differences, and neural support scores.

We stack two KNA--RST interaction blocks to progressively refine neural semantic representations. The output of each block serves as the semantic state for the next, while the original knowledge queries $Q_m$ are retained to guide neural attention. The two blocks have distinct parameters, each shared across neural modalities. Within each block, KNA estimates query-wise neural support, which RST uses to adapt semantic relationships. The final output forms the neural semantic features $F_m=\hat S_m^{(2)}\in\mathbb{R}^{80\times256}$. For retrieval, the final support scores are additionally supervised by relative visual affinities of training images. Each downstream task is trained separately, with the three modalities jointly optimized through:
\begin{equation}
\mathcal L_{\mathrm{joint}}
=\frac{1}{|\mathcal M|}
\sum_{m\in\mathcal M}\mathcal L_m,
\label{eq:joint_optimization}
\end{equation}
where $\mathcal L_m$ denotes the task-specific objective for modality $m$.

\subsection{Task-Specific Visual Decoding}

The learned neural semantic features $F_m$ support three visual decoding tasks, each trained separately with its corresponding objective. For image retrieval, consensus and fine features are adaptively fused to refine $z_m$ for similarity-based matching with InternViT-L28~\cite{chen2024internvl} image features through the frozen visual projector $P_m$. For image captioning, a query-based decoder predicts CLIP~\cite{radford2021learning} visual patch tokens from $F_m$ to condition the frozen Shikra-7B~\cite{chen2023shikra} model. For image reconstruction, a cross-attention readout combines $F_m$ and $z_m$ to predict InternViT-L28 visual features, which are converted into generation conditions through the Native-IP mapping and fed into SDXL-Turbo~\cite{sauer2024adversarial} with IP-Adapter~\cite{ye2023ip}.

\section{Experiments}
\label{sec:experiments}

\begin{figure*}[t]
\centering
\includegraphics[width=0.9\textwidth]{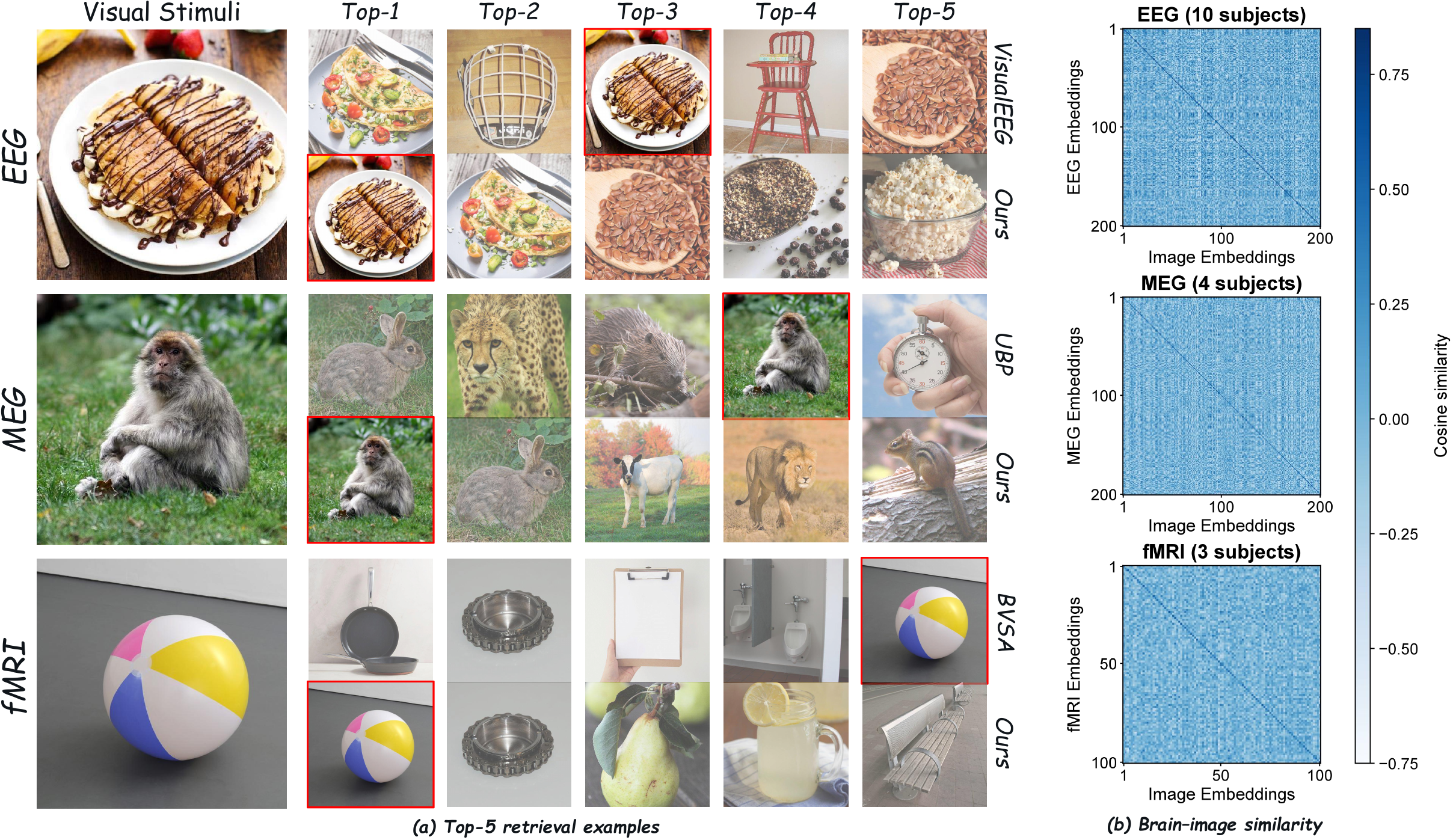}
\caption{\textbf{Qualitative comparison of image retrieval.}
(a) The Top-5 retrieval examples for EEG, MEG, and fMRI.
Red borders mark exact matches to the visual stimulus.
(b) Brain--image cosine similarity matrices across the three modalities, averaged over subjects. Diagonal entries indicate matched brain--image pairs.}
\label{fig:retrieval}
\end{figure*}

\begin{table*}[!t]
\centering
\caption{\textbf{Quantitative comparison of image reconstruction.}
Reconstruction quality is evaluated across EEG, MEG, and fMRI
under a joint cross-subject setting, using low- and
high-level metrics.
Best results are in bold.}
\label{tab:reconstruction}

\fontsize{8.5}{9.5}\selectfont
\setlength{\tabcolsep}{2.5pt}
\renewcommand{\arraystretch}{0.95}

\begin{tabular*}{\textwidth}{
@{\extracolsep{\fill}}
llcccccccc@{}
}
\toprule

& & \multicolumn{4}{c}{\textbf{Low-level}}
  & \multicolumn{4}{c}{\textbf{High-level}} \\

\cmidrule(lr){3-6}
\cmidrule(lr){7-10}

\textbf{Dataset} & \textbf{Method}
& PixCorr$\uparrow$
& SSIM$\uparrow$
& AlexNet(2)$\uparrow$
& AlexNet(5)$\uparrow$
& Inception$\uparrow$
& CLIP$\uparrow$
& EffNet-B$\downarrow$
& SwAV$\downarrow$ \\

\midrule

\multirow{2}{*}{THINGS-EEG}
& BrainFLORA
& 0.086 & 0.299 & 0.669 & 0.722
& 0.606 & 0.647 & 0.941 & 0.630 \\

& \textbf{Ours}
& \textbf{0.134} & \textbf{0.319}
& \textbf{0.796} & \textbf{0.876}
& \textbf{0.756} & \textbf{0.810}
& \textbf{0.860} & \textbf{0.533} \\

\midrule

\multirow{2}{*}{THINGS-MEG}
& BrainFLORA
& 0.066 & 0.229 & 0.571 & 0.639
& 0.612 & 0.614 & 0.960 & 0.674 \\

& \textbf{Ours}
& \textbf{0.103} & \textbf{0.295}
& \textbf{0.719} & \textbf{0.824}
& \textbf{0.704} & \textbf{0.760}
& \textbf{0.904} & \textbf{0.586} \\

\midrule

\multirow{2}{*}{THINGS-fMRI}
& BrainFLORA
& 0.063 & 0.294 & 0.603 & 0.638
& 0.576 & 0.612 & 0.964 & 0.671 \\

& \textbf{Ours}
& \textbf{0.082} & \textbf{0.301}
& \textbf{0.771} & \textbf{0.861}
& \textbf{0.742} & \textbf{0.816}
& \textbf{0.876} & \textbf{0.572} \\

\bottomrule
\end{tabular*}
\end{table*}

\begin{figure*}[t]
\centering
\includegraphics[width=0.90\textwidth]{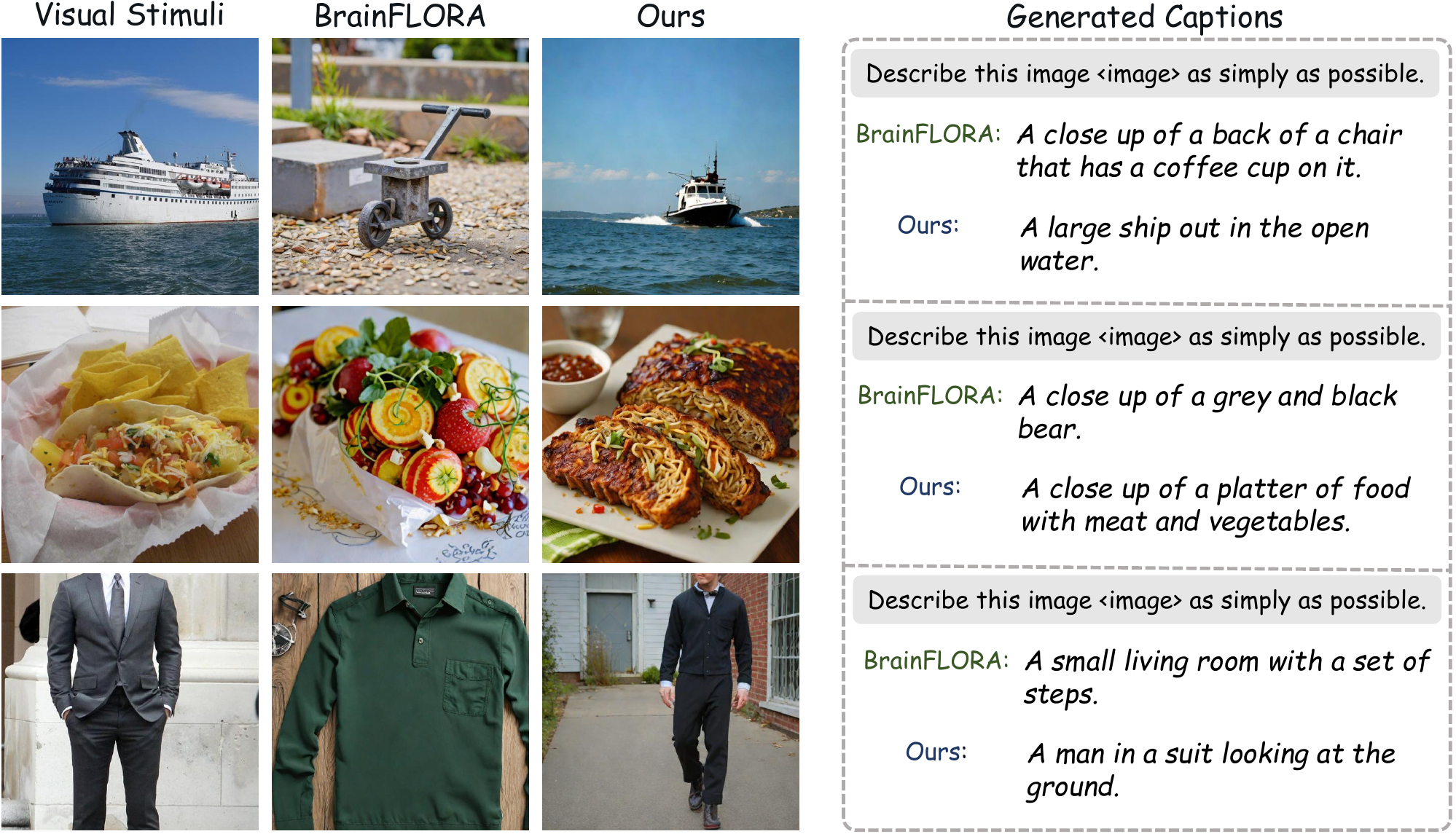}
\caption{\textbf{Qualitative comparison of image reconstruction and captioning.}
Each example shows the original visual stimulus (left), reconstructions from BrainFLORA (middle) and our method (right), along with their corresponding generated captions.}
\label{fig:recon_caption}
\end{figure*}

\subsection{Experimental Setup}
\label{sec:experimental_setup}

\noindent\textbf{Datasets.}
We conduct unpaired multimodal learning on THINGS-EEG~\cite{gifford2022large}, THINGS-MEG, and THINGS-fMRI~\cite{hebart2023things}. THINGS-EEG contains 10 subjects and 1,654 training concepts, each with 10 images repeated 4 times, and 200 unseen test concepts, each with one image repeated 80 times. THINGS-MEG comprises 4 subjects and 1,854 concepts, each containing 12 images viewed once. Following the zero-shot protocol, we exclude 200 test concepts, leaving 1,654 training concepts, while each of the 200 test images is repeated 12 times. THINGS-fMRI includes 3 subjects and 720 training concepts, each with 12 images viewed once, and 100 test concepts, each with one image repeated 12 times. Further details on dataset splits and preprocessing are provided in the supplementary material.

\noindent\textbf{Evaluation Metrics.}
We evaluate our method on image retrieval,
reconstruction, and captioning. For retrieval,
we report Top-1 accuracy under 2-way, 4-way,
and 10-way settings, and Top-1/Top-5 accuracy
under full-gallery retrieval to assess visual
discrimination across different candidate sets.
For reconstruction, following prior
works~\cite{ozcelik2023natural,benchetrit2024brain,li2024visual},
we adopt four low-level metrics, namely PixCorr,
SSIM, AlexNet(2), and AlexNet(5), to assess
visual fidelity, and four high-level metrics,
including Inception, CLIP, EffNet-B, and SwAV,
to measure semantic consistency. Higher scores
indicate better reconstruction quality, except
for EffNet-B and SwAV distances, where lower
values are preferred. For captioning, we employ
three reference-free metrics,
CLIPScore~\cite{hessel2021clipscore},
PAC-S~\cite{sarto2023positive}, and
FLEUR~\cite{lee2024fleur}, to evaluate
image-text semantic alignment, where higher
scores indicate better performance.

\noindent\textbf{Implementation details.}
All experiments are conducted in PyTorch on a single NVIDIA RTX PRO 6000 Blackwell GPU. Following BrainFLORA~\cite{li2025brainflora}, we jointly train across subjects within each modality and report subject-averaged test results. The modality-specific brain encoders and visual projectors are independently pretrained for 50 epochs using frozen InternViT-L28~\cite{chen2024internvl} features, with a batch size of 1024 and a learning rate of $1\times10^{-4}$, and remain frozen thereafter. The shared semantic network uses a hidden dimension of 256, 64 consensus queries, 16 fine queries, and two KNA--RST blocks. Each downstream task is trained separately for 50 epochs using AdamW with weight decay $1\times10^{-4}$, proportional modality batch sizes, and equally weighted modality losses. Training employs 5\% linear warmup followed by cosine annealing, BF16 precision, gradient clipping at 1.0, and a contrastive temperature of 0.07. Reconstruction uses frozen SDXL-Turbo~\cite{sauer2024adversarial} with IP-Adapter~\cite{ye2023ip}, while captioning uses frozen Shikra-7B~\cite{chen2023shikra}.

\subsection{Comparison and Evaluation}

We compare our method with representative visual
decoding approaches across three downstream tasks:
image retrieval, image reconstruction, and image
captioning. For image retrieval, we consider
NICE~\cite{song2024decoding},
EEGNetV4~\cite{lawhern2018eegnet},
B.D.~\cite{benchetrit2024brain},
MindEyeV2~\cite{scotti2024mindeye2},
UMBRAE~\cite{xia2024umbrae},
ATM-S~\cite{li2024visual},
CognitionCapturer~\cite{zhang2025cognitioncapturer},
MindBridge~\cite{wang2024mindbridge},
WAVE~\cite{wang2024decoding},
MB2C~\cite{wei2024mb2c},
BrainFLORA~\cite{li2025brainflora},
UBP~\cite{wu2025bridging},
BVSA~\cite{liu2026linguistic},
and VisualEEG~\cite{liu2026leveraging}.
For image reconstruction and captioning,
we compare our method with
BrainFLORA~\cite{li2025brainflora},
which supports all three brain modalities.
We conduct quantitative and qualitative evaluations
on THINGS-EEG, THINGS-MEG, and THINGS-fMRI
to assess decoding performance across different tasks.

\noindent\textbf{Quantitative Evaluation.}
As shown in Table~\ref{tab:retrieval}, our method
achieves the best full-gallery retrieval performance
across EEG, MEG, and fMRI. Compared with VisualEEG,
the strongest competing baseline, our method
achieves relative Top-1 improvements of 42.5\%,
16.3\%, and 31.9\%, respectively, with consistent
gains in Top-5 accuracy. These improvements are
particularly pronounced under larger retrieval
galleries, indicating stronger visual discrimination.
For image reconstruction, Table~\ref{tab:reconstruction}
shows that our method outperforms BrainFLORA
across all eight metrics, with relative improvements
of 30.2\%--56.1\% in PixCorr and 23.8\%--33.3\%
in CLIP identification accuracy. The consistent
gains in SSIM, AlexNet, and Inception, together
with lower feature distances, further demonstrate
improved visual fidelity and semantic preservation.
Similarly, Table~\ref{tab:caption} shows consistent
improvements in CLIPScore, PAC-S, and FLEUR,
indicating better semantic alignment between
generated descriptions and visual content.
Collectively, these results demonstrate the
effectiveness of combining modality-specific
brain--visual alignment with knowledge-guided
semantic learning across diverse visual decoding
tasks.

\noindent\textbf{Qualitative Evaluation.}
For a more intuitive comparison, we present
qualitative results across EEG, MEG, and fMRI
in Figs.~\ref{fig:retrieval} and
\ref{fig:recon_caption}. As shown in
Fig.~\ref{fig:retrieval}, our method consistently
ranks the target images first, whereas competing
methods retrieve them at lower ranks. The
corresponding brain--image similarity matrices
exhibit distinct diagonal patterns, suggesting
effective alignment between neural and visual
representations. Furthermore,
Fig.~\ref{fig:recon_caption} shows that our
method produces more semantically faithful
reconstructions than BrainFLORA, particularly
in preserving object identities and scene
content. The generated captions also better
capture the corresponding visual semantics,
while the baseline frequently misidentifies
the target objects. These observations further
demonstrate the ability of our method to
recover meaningful visual information from
heterogeneous neural signals.


\begin{table}[t]
\centering
\caption{Ablation study of key components in BrainCARVE on image retrieval, evaluated by Top-1 accuracy (\%) across EEG, MEG, and fMRI.}
\label{tab:ablation}
\footnotesize
\setlength{\tabcolsep}{3pt}
\renewcommand{\arraystretch}{1.05}
\begin{tabular*}{\columnwidth}{@{\extracolsep{\fill}}lcccc@{}}
\toprule
\textbf{Method}
& \textbf{EEG}
& \textbf{MEG}
& \textbf{fMRI}
& \textbf{Mean} \\
\midrule
Vanilla Joint Transformer
& 70.9 & 30.3 & 43.0 & 48.1 \\
w/o MASK
& 72.9 & 35.0 & 54.7 & 54.2 \\
KNA $\rightarrow$ Vanilla CA
& 73.5 & 35.1 & 53.7 & 54.1 \\
RST $\rightarrow$ Vanilla SA
& 73.2 & 34.4 & 53.3 & 53.6 \\
\textbf{BrainCARVE}
& \textbf{73.8} & \textbf{35.6}
& \textbf{55.0} & \textbf{54.8} \\
\bottomrule
\end{tabular*}
\end{table}

\begin{table}[t]
\centering
\begingroup
\definecolor{gaincol}{RGB}{0,200,85}
\definecolor{basecol}{RGB}{100,100,100}

\newcommand{\base}[1]{\textcolor{basecol}{#1}}
\newcommand{\gain}[1]{%
    \textsuperscript{\textcolor{gaincol}{$\uparrow\!#1$}}%
}
\newcommand{\nogain}{%
    \textsuperscript{\textcolor{basecol}{$0.0$}}%
}

\caption{
Top-1 retrieval accuracy (\%) of different brain encoders
without (Base) and with (+Joint) BrainCARVE's joint
semantic learning on THINGS-EEG, THINGS-MEG, and
THINGS-fMRI.}
\label{tab:backbone}

\small
\setlength{\tabcolsep}{3.8pt}
\renewcommand{\arraystretch}{1.15}

\begin{tabular}{@{}lcccccc@{}}
\toprule
& \multicolumn{2}{c}{EEG}
& \multicolumn{2}{c}{MEG}
& \multicolumn{2}{c}{fMRI} \\
\cmidrule(lr){2-3}
\cmidrule(lr){4-5}
\cmidrule(l){6-7}

Backbone
& \base{Base} & +Joint
& \base{Base} & +Joint
& \base{Base} & +Joint \\
\midrule

ShallowNet
& \base{49.0} & 50.0\gain{1.0}
& \base{21.1} & 21.3\gain{0.2}
& \base{26.3} & 27.3\gain{1.0} \\

DeepNet
& \base{41.8} & 43.0\gain{1.2}
& \base{14.6} & 15.5\gain{0.9}
& \base{26.3} & 26.7\gain{0.4} \\

TSConv
& \base{58.7} & 59.6\gain{0.9}
& \base{30.4} & 31.5\gain{1.1}
& \base{23.7} & 27.7\gain{4.0} \\

EEGProject
& \base{66.3} & \underline{67.9}\gain{1.6}
& \base{35.5} & \textbf{36.9}\gain{1.4}
& \base{32.7} & \underline{35.0}\gain{2.3} \\

\midrule

\textbf{Ours}
& \base{71.9} & \textbf{73.8}\gain{1.9}
& \base{34.4} & \underline{35.6}\gain{1.2}
& \base{53.5} & \textbf{55.0}\gain{1.5} \\

\bottomrule
\end{tabular}

\endgroup
\end{table}

\subsection{Ablation Studies}
\label{sec:ablation}

To validate the effectiveness of our proposed framework, we conduct comprehensive ablation studies on THINGS-EEG, THINGS-MEG, and THINGS-fMRI. Table~\ref{tab:ablation} evaluates the contributions of key components, while Table~\ref{tab:backbone} examines the effectiveness of joint semantic learning with different brain encoders. These experiments demonstrate the benefits of shared semantic knowledge and brain-conditioned relational learning, as well as the applicability of our framework to diverse neural architectures.

\noindent\textbf{Effectiveness of Key Components.}
As shown in Table~\ref{tab:ablation}, the complete framework achieves the highest mean Top-1 accuracy of 54.8\%, outperforming the vanilla joint Transformer by 6.7 percentage points. Removing MASK reduces the mean accuracy to 54.2\%, while replacing KNA and RST with vanilla attention mechanisms decreases it to 54.1\% and 53.6\%, respectively. 
These results demonstrate the complementary contributions of the proposed components. Specifically, MASK provides shared visual-language semantic knowledge to bridge unpaired brain modalities. Building upon this shared knowledge, KNA extracts sample-specific neural evidence, while RST further captures semantic relationships and distinctions through brain-conditioned relational interactions. The collaboration among these components enables effective integration of shared semantic knowledge and modality-specific neural evidence, thereby enhancing multimodal visual decoding.

\noindent\textbf{Effectiveness of Joint Semantic Learning.}
To further evaluate the effectiveness of our framework across different neural architectures, we replace the Stage-1 brain encoder with ShallowNet and DeepNet~\cite{schirrmeister2017deep}, TSConv~\cite{song2024decoding}, and EEGProject~\cite{wu2025bridging}. As shown in Table~\ref{tab:backbone}, incorporating our joint semantic learning consistently improves retrieval performance across all evaluated encoders and modalities. Notably, EEGProject achieves gains of 1.6, 1.4, and 2.3 percentage points on EEG, MEG, and fMRI, respectively, while TSConv improves by 4.0 points on fMRI. With our proposed encoder, joint semantic learning further yields gains of 1.9, 1.2, and 1.5 points on EEG, MEG, and fMRI, respectively. These results demonstrate that the proposed semantic learning mechanism consistently benefits diverse neural representations, highlighting its applicability beyond a specific encoder architecture.

\section{Conclusion}

In this study, we address the challenge of visual decoding across heterogeneous and unpaired brain modalities. We propose BrainCARVE, a unified framework that combines modality-specific brain-visual alignment with knowledge-guided joint semantic learning. By integrating shared visual-language knowledge with brain-conditioned relational interactions, our method enables collaborative learning across EEG, MEG, and fMRI without requiring cross-modal sample correspondence. Extensive experiments demonstrate that our method achieves competitive performance in image retrieval, reconstruction, and captioning, while ablation studies validate the effectiveness of its core components and joint semantic learning across different brain encoders. In conclusion, this work establishes a knowledge-guided approach to multimodal brain visual decoding that moves beyond conventional feature-centric alignment toward collaborative semantic learning.

\noindent\textbf{Limitations and Future Work.} While our method achieves competitive performance across EEG, MEG, and fMRI, the current framework primarily focuses on decoding static visual stimuli. Future work will explore extending joint semantic learning to dynamic visual scenarios, enabling more comprehensive modeling of neural representations and their underlying semantic relationships.

\FloatBarrier
\section*{LLM Usage Statement}
OpenAI ChatGPT was used to assist with relevant literature search, grammar checking, language polishing of the manuscript, and code implementation, modification, and debugging. All AI-assisted outputs were reviewed and verified by the authors, who take full responsibility for the work.

\makeatletter
\global\@colht\textheight
\global\@colroom\textheight
\global\vsize\textheight
\makeatother
{
    \raggedbottom
    \small
    \setlength{\bibsep}{0pt}
    \bibliographystyle{ieeenat_fullname}
    \bibliography{main,references_additions}

@inproceedings{li2025brainflora,
  title={Brainflora: Uncovering brain concept representation via multimodal neural embeddings},
  author={Li, Dongyang and Qin, Haoyang and Wu, Mingyang and Wei, Chen and Liu, Quanying},
  booktitle={Proceedings of the 33rd ACM International Conference on Multimedia},
  pages={5577--5586},
  year={2025}
}

@article{guo2026brain,
  title={Brain-OF: An Omnifunctional Foundation Model for fMRI, EEG and MEG},
  author={Guo, Hanning and Bi, Hanwen and Abdellatif, Farah and Galbenus, Andrei and Shah, Jon and Morrison, Abigail and Dammers, J{\"u}rgen and others},
  journal={arXiv preprint arXiv:2602.23410},
  year={2026}
}

@article{feng2025unveiling,
  title={Unveiling deep semantic uncertainty perception for language-anchored multi-modal vision-brain alignment},
  author={Feng, Zehui and Zhang, Chenqi and Wang, Mingru and Wei, Minuo and Cheng, Shiwei and Guan, Cuntai and Han, Ting},
  journal={arXiv preprint arXiv:2511.04078},
  year={2025}
}

@inproceedings{gao2026cinebrain,
  title={CineBrain: A Large-Scale Multi-Modal Audiovisual Brain Dataset for Brain-Conditioned Video Generation},
  author={Gao, Jianxiong and Liu, Yichang and Yang, Baofeng and Feng, Jianfeng and Fu, Yanwei},
  booktitle={Proceedings of the IEEE/CVF Conference on Computer Vision and Pattern Recognition},
  pages={36224--36234},
  year={2026}
}

@inproceedings{xia2024umbrae,
  title={Umbrae: Unified multimodal brain decoding},
  author={Xia, Weihao and de Charette, Raoul and Oztireli, Cengiz and Xue, Jing-Hao},
  booktitle={European Conference on Computer Vision},
  pages={242--259},
  year={2024},
  organization={Springer}
}

@article{yang2024neurobind,
  title={Neurobind: Towards unified multimodal representations for neural signals},
  author={Yang, Fengyu and Feng, Chao and Wang, Daniel and Wang, Tianye and Zeng, Ziyao and Xu, Zhiyang and Park, Hyoungseob and Ji, Pengliang and Zhao, Hanbin and Li, Yuanning and others},
  journal={arXiv preprint arXiv:2407.14020},
  year={2024}
}

@article{xiao2026brainomni,
  title={Brainomni: A brain foundation model for unified eeg and meg signals},
  author={Xiao, Qinfan and Cui, Ziyun and Zhang, Chi and Chen, Siqi and Wu, Wen and Thwaites, Andrew and Woolgar, Alexandra and Zhou, Bowen and Zhang, Chao},
  journal={Advances in Neural Information Processing Systems},
  volume={38},
  pages={41179--41212},
  year={2026}
}

@inproceedings{song2024decoding,
  title={Decoding natural images from eeg for object recognition},
  author={Song, Yonghao and Liu, Bingchuan and Li, Xiang and Shi, Nanlin and Wang, Yijun and Gao, Xiaorong},
  booktitle={International conference on learning representations},
  volume={2024},
  pages={47648--47665},
  year={2024}
}

@article{li2024visual,
  title={Visual decoding and reconstruction via eeg embeddings with guided diffusion},
  author={Li, Dongyang and Wei, Chen and Li, Shiying and Zou, Jiachen and Qin, Haoyang and Liu, Quanying},
  journal={arXiv preprint arXiv:2403.07721},
  year={2024}
}

@inproceedings{zhang2025cognitioncapturer,
  title={Cognitioncapturer: Decoding visual stimuli from human eeg signal with multimodal information},
  author={Zhang, Kaifan and He, Lihuo and Jiang, Xin and Lu, Wen and Wang, Di and Gao, Xinbo},
  booktitle={Proceedings of the AAAI Conference on Artificial Intelligence},
  volume={39},
  number={13},
  pages={14486--14493},
  year={2025}
}

@inproceedings{wu2025bridging,
  title={Bridging the vision-brain gap with an uncertainty-aware blur prior},
  author={Wu, Haitao and Li, Qing and Zhang, Changqing and He, Zhen and Ying, Xiaomin},
  booktitle={2025 IEEE/CVF Conference on Computer Vision and Pattern Recognition (CVPR)},
  pages={2246--2257},
  year={2025},
  organization={IEEE}
}

@article{liu2025vieeg,
  title={ViEEG: Hierarchical Visual Neural Representation for EEG Brain Decoding},
  author={Liu, Minxu and Guan, Donghai and Zheng, Chuhang and Tian, Chunwei and Wen, Jie and Zhu, Qi},
  journal={arXiv preprint arXiv:2505.12408},
  year={2025}
}

@inproceedings{benchetrit2024brain,
  title={Brain decoding: toward real-time reconstruction of visual perception},
  author={Benchetrit, Yohann and Banville, Hubert and King, Jean-R{\'e}mi},
  booktitle={International Conference on Learning Representations},
  volume={2024},
  pages={7846--7858},
  year={2024}
}

@article{scotti2024mindeye2,
  title={Mindeye2: Shared-subject models enable fmri-to-image with 1 hour of data},
  author={Scotti, Paul S and Tripathy, Mihir and Villanueva, Cesar Kadir Torrico and Kneeland, Reese and Chen, Tong and Narang, Ashutosh and Santhirasegaran, Charan and Xu, Jonathan and Naselaris, Thomas and Norman, Kenneth A and others},
  journal={arXiv preprint arXiv:2403.11207},
  year={2024}
}

@inproceedings{wang2024mindbridge,
  title={Mindbridge: A cross-subject brain decoding framework},
  author={Wang, Shizun and Liu, Songhua and Tan, Zhenxiong and Wang, Xinchao},
  booktitle={2024 IEEE/CVF Conference on Computer Vision and Pattern Recognition (CVPR)},
  pages={11333--11342},
  year={2024},
  organization={IEEE}
}

@article{hebart2023things,
  title={THINGS-data, a multimodal collection of large-scale datasets for investigating object representations in human brain and behavior},
  author={Hebart, Martin N and Contier, Oliver and Teichmann, Lina and Rockter, Adam H and Zheng, Charles Y and Kidder, Alexis and Corriveau, Anna and Vaziri-Pashkam, Maryam and Baker, Chris I},
  journal={Elife},
  volume={12},
  pages={e82580},
  year={2023},
  publisher={eLife Sciences Publications, Ltd}
}

@article{gifford2022large,
  title={A large and rich EEG dataset for modeling human visual object recognition},
  author={Gifford, Alessandro T and Dwivedi, Kshitij and Roig, Gemma and Cichy, Radoslaw M},
  journal={NeuroImage},
  volume={264},
  pages={119754},
  year={2022},
  publisher={Elsevier}
}

@article{hebart2020revealing,
  title={Revealing the multidimensional mental representations of natural objects underlying human similarity judgements},
  author={Hebart, Martin N and Zheng, Charles Y and Pereira, Francisco and Baker, Chris I},
  journal={Nature human behaviour},
  volume={4},
  number={11},
  pages={1173--1185},
  year={2020},
  publisher={Nature Publishing Group UK, London}
}

@article{du2025human,
  title={Human-like object concept representations emerge naturally in multimodal large language models},
  author={Du, Changde and Fu, Kaicheng and Wen, Bincheng and Sun, Yi and Peng, Jie and Wei, Wei and Gao, Ying and Wang, Shengpei and Zhang, Chuncheng and Li, Jinpeng and others},
  journal={Nature Machine Intelligence},
  volume={7},
  number={6},
  pages={860--875},
  year={2025},
  publisher={Nature Publishing Group UK, London}
}

@inproceedings{radford2021learning,
  title={Learning transferable visual models from natural language supervision},
  author={Radford, Alec and Kim, Jong Wook and Hallacy, Chris and Ramesh, Aditya and Goh, Gabriel and Agarwal, Sandhini and Sastry, Girish and Askell, Amanda and Mishkin, Pamela and Clark, Jack and others},
  booktitle={International conference on machine learning},
  pages={8748--8763},
  year={2021},
  organization={PmLR}
}

@article{chen2023shikra,
  title={Shikra: Unleashing multimodal llm's referential dialogue magic},
  author={Chen, Keqin and Zhang, Zhao and Zeng, Weili and Zhang, Richong and Zhu, Feng and Zhao, Rui},
  journal={arXiv preprint arXiv:2306.15195},
  year={2023}
}

@inproceedings{liu2026linguistic,
  title={Linguistic Priors for Visual Decoupling: Towards Symmetric Vision-Brain Alignment},
  author={Liu, Dongjun and Dai, Weichen and Qian, Jingsheng and Liu, Honggang and Yi, Hangjie and Kong, Wanzeng},
  booktitle={Proceedings of the IEEE/CVF Conference on Computer Vision and Pattern Recognition},
  pages={7869--7878},
  year={2026}
}

@article{lawhern2018eegnet,
  title={EEGNet: a compact convolutional neural network for EEG-based brain--computer interfaces},
  author={Lawhern, Vernon J and Solon, Amelia J and Waytowich, Nicholas R and Gordon, Stephen M and Hung, Chou P and Lance, Brent J},
  journal={Journal of neural engineering},
  volume={15},
  number={5},
  pages={056013},
  year={2018},
  publisher={iOP Publishing}
}

@article{wang2024decoding,
  title={Decoding visual experience and mapping semantics through whole-brain analysis using fMRI foundation models},
  author={Wang, Yanchen and Turnbull, Adam and Xiang, Tiange and Xu, Yunlong and Zhou, Sa and Masoud, Adnan and Azizi, Shekoofeh and Lin, Feng Vankee and Adeli, Ehsan},
  journal={arXiv preprint arXiv:2411.07121},
  year={2024}
}

@inproceedings{wei2024mb2c,
  title={Mb2c: Multimodal bidirectional cycle consistency for learning robust visual neural representations},
  author={Wei, Yayun and Cao, Lei and Li, Hao and Dong, Yilin},
  booktitle={Proceedings of the 32nd ACM International Conference on Multimedia},
  pages={8992--9000},
  year={2024}
}

@inproceedings{liu2026leveraging,
  title={Leveraging visual blur perception characteristics for EEG decoding},
  author={Liu, Wenchao and Li, Hongwei and Xu, Zhouyang and Ma, Lin and Li, Haifeng},
  booktitle={Proceedings of the AAAI Conference on Artificial Intelligence},
  volume={40},
  number={21},
  pages={17580--17588},
  year={2026}
}

@article{ferrante2025towards,
  title={Towards neural foundation models for vision: Aligning EEG, MEG, and fMRI representations for decoding, encoding, and modality conversion},
  author={Ferrante, Matteo and Boccato, Tommaso and Rashkov, Grigorii and Toschi, Nicola},
  journal={Information Fusion},
  pages={103650},
  year={2025},
  publisher={Elsevier}
}

@article{tang2026one,
  title={One Brain, Omni Modalities: Towards Unified Non-Invasive Brain Decoding with Large Language Models},
  author={Tang, Changli and Li, Shurui and Wang, Junliang and Xiao, Qinfan and Zhai, Zhonghao and Bai, Lei and Qiao, Yu and Zhou, Bowen and Wu, Wen and Li, Yuanning and others},
  journal={arXiv preprint arXiv:2602.21522},
  year={2026}
}

@article{kriegeskorte2008representational,
  title={Representational similarity analysis-connecting the branches of systems neuroscience},
  author={Kriegeskorte, Nikolaus and Mur, Marieke and Bandettini, Peter A},
  journal={Frontiers in systems neuroscience},
  volume={2},
  pages={249},
  year={2008},
  publisher={Frontiers}
}

@article{cichy2016similarity,
  title={Similarity-based fusion of MEG and fMRI reveals spatio-temporal dynamics in human cortex during visual object recognition},
  author={Cichy, Radoslaw Martin and Pantazis, Dimitrios and Oliva, Aude},
  journal={Cerebral cortex},
  volume={26},
  number={8},
  pages={3563--3579},
  year={2016},
  publisher={Oxford University Press}
}

@article{vafaei2026brain,
  title={Brain-aligning of semantic vectors improves neural decoding of visual stimuli},
  author={Vafaei, Shirin and Fukuma, Ryohei and Yanagisawa, Takufumi and Yang, Huixiang and Oshino, Satoru and Tani, Naoki and Khoo, Hui Ming and Sugano, Hidenori and Iimura, Yasushi and Suzuki, Hiroharu and others},
  journal={Communications Biology},
  volume={9},
  number={1},
  pages={206},
  year={2026},
  publisher={Nature Publishing Group UK, London}
}

@inproceedings{xia2025exploring,
  title={Exploring the visual feature space for multimodal neural decoding},
  author={Xia, Weihao and Oztireli, Cengiz},
  booktitle={2025 IEEE/CVF International Conference on Computer Vision (ICCV)},
  pages={4370--4379},
  year={2025},
  organization={IEEE}
}

@article{du2023decoding,
  title={Decoding visual neural representations by multimodal learning of brain-visual-linguistic features},
  author={Du, Changde and Fu, Kaicheng and Li, Jinpeng and He, Huiguang},
  journal={IEEE Transactions on Pattern Analysis and Machine Intelligence},
  volume={45},
  number={9},
  pages={10760--10777},
  year={2023},
  publisher={IEEE}
}

@article{wei2024cocog,
  title={Cocog: Controllable visual stimuli generation based on human concept representations},
  author={Wei, Chen and Zou, Jiachen and Heinke, Dietmar and Liu, Quanying},
  journal={arXiv preprint arXiv:2404.16482},
  year={2024}
}

@inproceedings{chen2025bridging,
  title={Bridging the gap between brain and machine in interpreting visual semantics: Towards self-adaptive brain-to-text decoding},
  author={Chen, Jiaxuan and Qi, Yu and Wang, Yueming and Pan, Gang},
  booktitle={2025 IEEE/CVF International Conference on Computer Vision (ICCV)},
  pages={21938--21948},
  year={2025},
  organization={IEEE}
}

@inproceedings{hessel2021clipscore,
  title={Clipscore: A reference-free evaluation metric for image captioning},
  author={Hessel, Jack and Holtzman, Ari and Forbes, Maxwell and Le Bras, Ronan and Choi, Yejin},
  booktitle={Proceedings of the 2021 conference on empirical methods in natural language processing},
  pages={7514--7528},
  year={2021}
}

@inproceedings{sarto2023positive,
  title={Positive-augmented contrastive learning for image and video captioning evaluation},
  author={Sarto, Sara and Barraco, Manuele and Cornia, Marcella and Baraldi, Lorenzo and Cucchiara, Rita},
  booktitle={2023 IEEE/CVF Conference on Computer Vision and Pattern Recognition (CVPR)},
  pages={6914--6924},
  year={2023},
  organization={IEEE}
}

@inproceedings{lee2024fleur,
  title={Fleur: An explainable reference-free evaluation metric for image captioning using a large multimodal model},
  author={Lee, Yebin and Park, Imseong and Kang, Myungjoo},
  booktitle={Proceedings of the 62nd Annual Meeting of the Association for Computational Linguistics (Volume 1: Long Papers)},
  pages={3732--3746},
  year={2024}
}

@article{ozcelik2023natural,
  title={Natural scene reconstruction from fMRI signals using generative latent diffusion},
  author={Ozcelik, Furkan and VanRullen, Rufin},
  journal={Scientific Reports},
  volume={13},
  number={1},
  pages={15666},
  year={2023},
  publisher={Nature Publishing Group UK, London}
}

@article{schirrmeister2017deep,
  title={Deep learning with convolutional neural networks for EEG decoding and visualization},
  author={Schirrmeister, Robin Tibor and Springenberg, Jost Tobias and Fiederer, Lukas Dominique Josef and Glasstetter, Martin and Eggensperger, Katharina and Tangermann, Michael and Hutter, Frank and Burgard, Wolfram and Ball, Tonio},
  journal={Human brain mapping},
  volume={38},
  number={11},
  pages={5391--5420},
  year={2017},
  publisher={Wiley Online Library}
}

@inproceedings{chen2024internvl,
  title={Internvl: Scaling up vision foundation models and aligning for generic visual-linguistic tasks},
  author={Chen, Zhe and Wu, Jiannan and Wang, Wenhai and Su, Weijie and Chen, Guo and Xing, Sen and Zhong, Muyan and Zhang, Qinglong and Zhu, Xizhou and Lu, Lewei and others},
  booktitle={Proceedings of the IEEE/CVF conference on computer vision and pattern recognition},
  pages={24185--24198},
  year={2024}
}

@article{oord2018representation,
  title={Representation learning with contrastive predictive coding},
  author={Oord, Aaron van den and Li, Yazhe and Vinyals, Oriol},
  journal={arXiv preprint arXiv:1807.03748},
  year={2018}
}

@article{ye2023ip,
  title={Ip-adapter: Text compatible image prompt adapter for text-to-image diffusion models},
  author={Ye, Hu and Zhang, Jun and Liu, Sibo and Han, Xiao and Yang, Wei},
  journal={arXiv preprint arXiv:2308.06721},
  year={2023}
}

@inproceedings{sauer2024adversarial,
  title={Adversarial diffusion distillation},
  author={Sauer, Axel and Lorenz, Dominik and Blattmann, Andreas and Rombach, Robin},
  booktitle={European Conference on Computer Vision},
  pages={87--103},
  year={2024},
  organization={Springer}
}

@article{mcinnes2018umap,
  title={{UMAP}: Uniform Manifold Approximation and Projection for Dimension Reduction},
  author={McInnes, Leland and Healy, John and Melville, James},
  journal={arXiv preprint arXiv:1802.03426},
  year={2018},
  url={https://arxiv.org/abs/1802.03426}
}

@inproceedings{loshchilov2019decoupled,
  title={Decoupled Weight Decay Regularization},
  author={Loshchilov, Ilya and Hutter, Frank},
  booktitle={International Conference on Learning Representations},
  year={2019},
  url={https://openreview.net/forum?id=Bkg6RiCqY7}
}
    \clearpage
}
\onecolumn
\setlength{\intextsep}{8pt plus 2pt minus 2pt}
\setlength{\floatsep}{8pt plus 2pt minus 2pt}
\begin{center}
{\Large\bfseries
BrainCARVE: Visual-Semantic Knowledge-Grounded
Multimodal Relational Learning for Unpaired Brain Decoding
\par}

\vspace{1em}

{\large Supplementary Material}
\end{center}

\appendix


\renewcommand{\topfraction}{0.95}
\renewcommand{\bottomfraction}{0.95}
\renewcommand{\textfraction}{0.04}
\renewcommand{\floatpagefraction}{0.78}
\setcounter{topnumber}{3}
\setcounter{bottomnumber}{3}
\setcounter{totalnumber}{5}
\section{Experimental Details}
\label{sec:supp_exp}

\subsection{Details of the Datasets}
\label{sec:supp_datasets}

The THINGS datasets provide large-scale neural recordings for investigating visual object representations across electroencephalography (EEG), magnetoencephalography (MEG), and functional magnetic resonance imaging (fMRI). Derived from the THINGS image database, these datasets contain neural responses to diverse natural object images under different recording conditions. In our experiments, we adopt the established training and test splits for each modality, following the joint cross-subject evaluation setting.

\paragraph{THINGS-EEG Dataset.}
The THINGS-EEG2 dataset~\cite{gifford2022large} contains EEG recordings from 10 subjects performing a visual object recognition task under a rapid serial visual presentation (RSVP) paradigm. Each image is presented for 100\,ms, followed by a 100\,ms blank interval. The training set comprises 1,654 object concepts with 10 images per concept, each repeated four times, while the test set contains 200 unseen concepts with one image per concept, repeated 80 times. EEG signals were acquired at 1,000\,Hz using a 64-channel recording system. Following standard preprocessing, the signals are band-pass filtered between 0.1 and 100\,Hz, baseline-corrected using the pre-stimulus interval, and downsampled to 250\,Hz. We retain 63 EEG channels and the 0--1,000\,ms post-stimulus interval, yielding inputs of size $63\times250$. Repeated responses are averaged according to the dataset protocol, resulting in 16,540 training samples and 200 test samples per subject.

\paragraph{THINGS-MEG Dataset.}
The THINGS-MEG dataset~\cite{hebart2023things} comprises recordings from four subjects who viewed natural object images under an oddball detection paradigm. Each stimulus is displayed for 500\,ms, followed by an inter-stimulus interval of $1,000\pm200$\,ms. MEG signals were originally acquired using a CTF 275-channel system at 1,200\,Hz. The recordings are preprocessed through band-pass filtering, baseline correction, and downsampling to 200\,Hz. We use the preprocessed signals with 271 channels and 201 temporal samples, corresponding to the 0--1,000\,ms post-stimulus interval. The original dataset contains 1,854 object concepts, each associated with 12 distinct images. Following the zero-shot retrieval protocol, we exclude the 200 test concepts from training, resulting in 19,848 training images from 1,654 concepts. The test set contains 200 unseen concepts, each represented by one image repeated 12 times, with repeated responses averaged for evaluation.

\paragraph{THINGS-fMRI Dataset.}
The THINGS-fMRI dataset~\cite{hebart2023things} contains functional magnetic resonance imaging recordings from three subjects viewing natural object images. Data were acquired using a 3T Siemens Magnetom Prisma scanner with a 32-channel head coil and a spatial resolution of 2\,mm isotropic. The original preprocessing pipeline includes motion correction, distortion correction, anatomical alignment, and independent component analysis-based denoising. Stimulus-related blood-oxygen-level-dependent (BOLD) responses are estimated using a regularized general linear model to obtain voxel-wise neural representations. The training set comprises 720 object concepts with 12 images per concept, resulting in 8,640 training samples. The test set contains 100 images, each repeated 12 times, with repeated responses averaged for evaluation. We use the preprocessed voxel responses as neural inputs and perform image retrieval within a 100-image candidate gallery.

\subsection{Brain Encoder Architectures}
\label{sec:supp_encoders}

To evaluate the generalizability of our framework, we consider five brain encoders with different architectural designs: ShallowNet, DeepNet, TSConv, EEGProject, and our proposed encoder. These architectures cover conventional convolutional networks, MLP-based representations, and dynamically conditioned feature extraction. Their main characteristics are described below.

\paragraph{ShallowNet.}
ShallowNet uses a lightweight temporal--spatial convolutional design inspired by established EEG decoding networks~\cite{schirrmeister2017deep}. The evaluated implementation applies temporal and full-sensor spatial convolutions, batch normalization, ELU activation, average pooling, and dropout.

\paragraph{DeepNet.}
DeepNet~\cite{schirrmeister2017deep} extends conventional temporal-spatial convolution with multiple hierarchical convolutional blocks. Its deeper architecture progressively extracts neural features through nonlinear transformations and pooling operations, enabling more complex representation learning.

\paragraph{TSConv.}
TSConv~\cite{song2024decoding} adopts a convolution-based design for temporal-spatial feature extraction. Temporal convolutions capture local neural dynamics, while spatial convolutions aggregate information across recording channels. The resulting features are flattened and projected into the target representation space.

\paragraph{EEGProject.}
EEGProject~\cite{wu2025bridging} is a lightweight MLP-based encoder that maps flattened neural signals directly into the target representation space without explicit temporal or spatial filtering. It employs a residual bottleneck with linear projections, GELU activation, dropout with a rate of 0.3, and LayerNorm for feature refinement.

\paragraph{Our Encoder.}
Our encoder employs modality-specific feature extraction within a unified representation learning design. For EEG and MEG, Temporal-Conditioned Spatial Convolution (TCSC) dynamically combines low-rank spatial kernels conditioned on temporal segment statistics, followed by a residual MLP. For fMRI, a conditional low-rank voxel mixer and residual MLP are employed to model voxel-wise responses. The extracted features are projected into a 1,024-dimensional space for brain--visual alignment.

\begin{table}[t]
\centering
\caption{Comparison of brain encoder architectures and key hyperparameters.}
\label{tab:supp_encoders}
\small
\setlength{\tabcolsep}{7pt}
\begin{tabular}{lcccc}
\toprule
\textbf{Model} &
\textbf{Core Mechanism} &
\textbf{Temporal Kernel} &
\textbf{Spatial Kernel} &
\textbf{Attention Heads} \\
\midrule
ShallowNet & Shallow CNN & -- & $(C,1)$ & N/A \\
DeepNet & Deep CNN & -- & $(C,1)$ & N/A \\
TSConv & Pure CNN & $(1,25)$ & $(C,1)$ & N/A \\
EEGProject & MLP (Flattened) & N/A & N/A & N/A \\
\midrule
Ours (EEG/MEG) & TCSC + MLP & Adaptive & Dynamic & N/A \\
Ours (fMRI) & Voxel Mixer + MLP & N/A & Low-rank Mixing & N/A \\
\bottomrule
\end{tabular}
\end{table}

\subsection{Training and Evaluation Protocol}
\label{sec:supp_implementation}

\paragraph{Training protocol.}
Stage~1 independently pretrains the brain encoder and visual projector for each modality using paired brain--image samples. These modules are frozen in Stage~2, where the shared semantic modules are jointly optimized across EEG, MEG, and fMRI without cross-modal sample correspondence. Retrieval, captioning, and reconstruction are trained separately with task-specific objectives.

\paragraph{Training objectives.}
The three tasks share the semantic learning architecture but adopt different supervision objectives. Retrieval combines symmetric multi-positive InfoNCE with support-ordering and output-relation losses. Captioning supervises CLIP visual patches, while reconstruction aligns the predicted projected-L28 features with the corresponding image targets:
\begin{align}
\mathcal L_m^{\mathrm{ret}}
&= \mathcal L_{\mathrm{NCE}}
+ \lambda_r \mathcal L_{\mathrm{rel}}
+ \lambda_o \mathcal L_{\mathrm{out\text{-}rel}},\\
\mathcal L_m^{\mathrm{cap}}
&= \operatorname{MSE}(\widehat T,T)
+ \lambda_c\mathbb E[1-\cos(\widehat T,T)]
+ \lambda_p\mathcal L_{\mathrm{pool}},\\
\mathcal L_m^{\mathrm{rec}}
&= \mathcal L_{\mathrm{diag}}
+ \mathbb E[1-\cos(p_m,y_m)]
+ 1024\operatorname{MSE}(p_m,y_m).
\end{align}
Here, $T$ denotes the teacher visual patches, $p_m$ is the unnormalized reconstruction prediction, and $y_m$ is the normalized projected visual target. $\mathcal L_{\mathrm{pool}}$ provides contrastive supervision on pooled patches, while $\mathcal L_{\mathrm{diag}}$ uses diagonal positive pairs. We set $\lambda_r=4.0055\times10^{-5}$, $\lambda_o=1.6337$, $\lambda_c=0.14211$, and $\lambda_p=0.0015049$, with a contrastive temperature of 0.07.

\paragraph{Optimization details.}
We use AdamW~\cite{loshchilov2019decoupled} with weight decay $10^{-4}$. Stage~1 is trained for 50 epochs with learning rate $10^{-4}$ and batch size 1,024. Stage~2 uses 50 epochs and 162 joint updates per epoch, equally weighting the three modality losses. We employ BF16 precision, gradient clipping at 1.0, 5\% linear warmup followed by cosine decay, and random seed 24. Task-specific learning rates and modality batch sizes are summarized in Table~\ref{tab:supp_training}.

\begin{table}[t]
\centering
\caption{Stage~2 learning rates and modality batch sizes. All tasks use 50 epochs and 162 joint updates per epoch.}
\label{tab:supp_training}
\small
\setlength{\tabcolsep}{6pt}
\begin{tabular}{llll}
\toprule
Task & Shared Core & Task Interface & EEG / MEG / fMRI Batch \\
\midrule
Retrieval
& $10^{-6}$
& Fusion/readout: $10^{-5}$
& $1020$--$1021$ / $490$--$491$ / $160$ \\
Captioning
& $5\times10^{-6}$
& Memory: $5\times10^{-5}$; decoder: $10^{-4}$
& Same \\
Reconstruction
& $5\times10^{-6}$
& Readout: $5\times10^{-5}$
& Same \\
\bottomrule
\end{tabular}
\end{table}

\paragraph{Evaluation and generation.}
Image retrieval is evaluated separately for each subject using the full gallery of 200 EEG/MEG or 100 fMRI images, with results averaged across subjects. Captioning is evaluated using CLIPScore~\cite{hessel2021clipscore}, PAC-S~\cite{sarto2023positive}, and FLEUR~\cite{lee2024fleur}, while reconstruction follows the eight-metric protocol of BrainFLORA~\cite{li2025brainflora}. Caption generation uses deterministic Shikra decoding with at most 64 new tokens. Image reconstruction uses $512\times512$ resolution, four diffusion steps, an empty prompt, guidance scale 0, IP-Adapter scale 1, trailing timesteps, and a fixed seed of 42.

\FloatBarrier
\section{Additional Quantitative Results}
\label{sec:supp_results}

\subsection{Subject-Wise Performance}
\label{sec:supp_subject}

To examine performance across individuals, we report results for all 17 subjects. Table~\ref{tab:supp_subject_results} presents retrieval and captioning, and Table~\ref{tab:supp_subject_reconstruction} presents reconstruction. These results extend the modality-level comparisons in the main paper to individual subjects under the same evaluation protocol.

\begin{table}[!htbp]
\centering
\caption{Subject-wise image retrieval and captioning performance of BrainCARVE on THINGS-EEG, THINGS-MEG, and THINGS-fMRI. Retrieval accuracies are reported in \%, while captioning metrics retain their original scales. Avg. denotes the mean across subjects.}
\label{tab:supp_subject_results}

\small
\renewcommand{\arraystretch}{1.12}
\setlength{\tabcolsep}{3pt}

\begin{minipage}[t]{0.49\textwidth}
\vspace{0pt}
\centering

\begin{tabular*}{\linewidth}{@{\extracolsep{\fill}}lccccc@{}}
\toprule
\multicolumn{6}{c}{\textbf{THINGS-EEG (200-way)}} \\
\midrule
& \multicolumn{2}{c}{\textbf{Retrieval}}
& \multicolumn{3}{c}{\textbf{Captioning}} \\
\cmidrule(lr){2-3}
\cmidrule(lr){4-6}

Subject
& Top-1$\uparrow$
& Top-5$\uparrow$
& CLIPScore$\uparrow$
& PAC-S$\uparrow$
& FLEUR$\uparrow$ \\
\midrule
S01 & 73.0 & 93.0 & .494 & .618 & .217 \\
S02 & 67.5 & 95.0 & .493 & .611 & .222 \\
S03 & 79.0 & 97.5 & .495 & .615 & .210 \\
S04 & 69.5 & 94.5 & .496 & .617 & .210 \\
S05 & 66.0 & 92.5 & .486 & .612 & .204 \\
S06 & 75.0 & 94.0 & .492 & .614 & .198 \\
S07 & 70.5 & 90.0 & .488 & .613 & .200 \\
S08 & 80.5 & 96.0 & .510 & .627 & .234 \\
S09 & 78.0 & 94.5 & .502 & .620 & .201 \\
S10 & 78.5 & 97.0 & .503 & .628 & .226 \\
\midrule
\textbf{Avg.}
& \textbf{73.75}
& \textbf{94.40}
& \textbf{.496}
& \textbf{.618}
& \textbf{.212} \\
\bottomrule
\end{tabular*}

\end{minipage}
\hfill
\begin{minipage}[t]{0.49\textwidth}
\vspace{0pt}
\centering

\begin{tabular*}{\linewidth}{@{\extracolsep{\fill}}lccccc@{}}
\toprule
\multicolumn{6}{c}{\textbf{THINGS-MEG (200-way)}} \\
\midrule
& \multicolumn{2}{c}{\textbf{Retrieval}}
& \multicolumn{3}{c}{\textbf{Captioning}} \\
\cmidrule(lr){2-3}
\cmidrule(lr){4-6}

Subject
& Top-1$\uparrow$
& Top-5$\uparrow$
& CLIPScore$\uparrow$
& PAC-S$\uparrow$
& FLEUR$\uparrow$ \\
\midrule
S01 & 15.5 & 43.0 & .463 & .585 & .139 \\
S02 & 60.0 & 86.5 & .508 & .621 & .205 \\
S03 & 46.5 & 75.0 & .493 & .606 & .176 \\
S04 & 20.5 & 47.5 & .465 & .575 & .140 \\
\midrule
\textbf{Avg.}
& \textbf{35.63}
& \textbf{63.00}
& \textbf{.482}
& \textbf{.597}
& \textbf{.165} \\

\midrule
\multicolumn{6}{c}{\textbf{THINGS-fMRI (100-way)}} \\
\midrule
S01 & 62.0 & 90.0 & .509 & .608 & .182 \\
S02 & 59.0 & 92.0 & .514 & .619 & .213 \\
S03 & 44.0 & 80.0 & .488 & .589 & .164 \\
\midrule
\textbf{Avg.}
& \textbf{55.00}
& \textbf{87.33}
& \textbf{.504}
& \textbf{.605}
& \textbf{.186} \\
\bottomrule
\end{tabular*}

\end{minipage}
\end{table}

\paragraph{Retrieval.}
The mean full-gallery Top-1 accuracies are 73.75\%, 35.63\%, and 55.00\% for EEG, MEG, and fMRI. All ten EEG subjects achieve Top-5 accuracy of at least 90\%. MEG shows a wider subject range, from 15.5\% to 60.0\% Top-1, while fMRI ranges from 44.0\% to 62.0\%. The subject-level results provide the individual performance underlying the averages reported in the main paper.

\paragraph{Captioning and reconstruction.}
Captioning metrics are reported on their original scales. The mean CLIPScore values are 0.496/0.482/0.504 for EEG/MEG/fMRI, with PAC-S values of 0.618/0.597/0.605 and FLEUR values of 0.212/0.165/0.186. For reconstruction, the mean CLIP scores are 0.810/0.760/0.816 for EEG/MEG/fMRI, and the corresponding AlexNet(5) scores are 0.876/0.824/0.861. The complete subject-wise table includes both image-structure and perceptual metrics, allowing these aspects of reconstruction to be examined together.

\begin{table}[t]
\centering
\caption{Subject-wise image reconstruction performance of BrainCARVE.
Average denotes the mean across subjects.}
\label{tab:supp_subject_reconstruction}
\small
\setlength{\tabcolsep}{4pt}
\renewcommand{\arraystretch}{0.97}

\resizebox{0.95\textwidth}{!}{%
\begin{tabular}{@{}llrrrrrrrr@{}}
\toprule
& & \multicolumn{4}{c}{\textbf{Low-level}}
  & \multicolumn{4}{c}{\textbf{High-level}} \\
\cmidrule(lr){3-6}\cmidrule(lr){7-10}
\textbf{Modality} & \textbf{Subject}
& PixCorr$\uparrow$ & SSIM$\uparrow$
& AlexNet(2)$\uparrow$ & AlexNet(5)$\uparrow$
& Inception$\uparrow$ & CLIP$\uparrow$
& EffNet-B$\downarrow$ & SwAV$\downarrow$ \\
\midrule

EEG & S01 & 0.156 & 0.312 & 0.796 & 0.873 & 0.723 & 0.794 & 0.867 & 0.549 \\
    & S02 & 0.139 & 0.319 & 0.806 & 0.879 & 0.779 & 0.818 & 0.858 & 0.522 \\
    & S03 & 0.140 & 0.317 & 0.801 & 0.878 & 0.760 & 0.824 & 0.856 & 0.529 \\
    & S04 & 0.138 & 0.318 & 0.777 & 0.874 & 0.784 & 0.827 & 0.855 & 0.531 \\
    & S05 & 0.103 & 0.293 & 0.762 & 0.849 & 0.718 & 0.786 & 0.887 & 0.553 \\
    & S06 & 0.141 & 0.315 & 0.823 & 0.892 & 0.769 & 0.808 & 0.864 & 0.537 \\
    & S07 & 0.107 & 0.313 & 0.772 & 0.858 & 0.746 & 0.783 & 0.869 & 0.549 \\
    & S08 & 0.147 & 0.340 & 0.813 & 0.906 & 0.768 & 0.831 & 0.843 & 0.520 \\
    & S09 & 0.130 & 0.344 & 0.809 & 0.872 & 0.724 & 0.797 & 0.867 & 0.531 \\
    & S10 & 0.137 & 0.324 & 0.803 & 0.879 & 0.790 & 0.833 & 0.835 & 0.511 \\
    & \textbf{Average}
    & \textbf{0.134} & \textbf{0.319} & \textbf{0.796} & \textbf{0.876}
    & \textbf{0.756} & \textbf{0.810} & \textbf{0.860} & \textbf{0.533} \\

\midrule
MEG & S01 & 0.081 & 0.266 & 0.651 & 0.760 & 0.676 & 0.741 & 0.922 & 0.613 \\
    & S02 & 0.115 & 0.321 & 0.798 & 0.910 & 0.759 & 0.830 & 0.872 & 0.538 \\
    & S03 & 0.112 & 0.308 & 0.730 & 0.851 & 0.721 & 0.761 & 0.901 & 0.576 \\
    & S04 & 0.104 & 0.285 & 0.696 & 0.775 & 0.659 & 0.706 & 0.922 & 0.617 \\
    & \textbf{Average}
    & \textbf{0.103} & \textbf{0.295} & \textbf{0.719} & \textbf{0.824}
    & \textbf{0.704} & \textbf{0.760} & \textbf{0.904} & \textbf{0.586} \\

\midrule
fMRI & S01 & 0.072 & 0.309 & 0.788 & 0.869 & 0.765 & 0.845 & 0.871 & 0.563 \\
     & S02 & 0.099 & 0.320 & 0.795 & 0.884 & 0.757 & 0.812 & 0.875 & 0.562 \\
     & S03 & 0.075 & 0.274 & 0.729 & 0.830 & 0.703 & 0.792 & 0.883 & 0.592 \\
     & \textbf{Average}
     & \textbf{0.082} & \textbf{0.301} & \textbf{0.771} & \textbf{0.861}
     & \textbf{0.742} & \textbf{0.816} & \textbf{0.876} & \textbf{0.572} \\

\bottomrule
\end{tabular}%
}
\end{table}

\paragraph{Subject variability and test-image uncertainty.}
Table~\ref{tab:supp_retrieval_uncertainty} reports the standard deviation across subjects and a conditional 95\% image-cluster bootstrap interval for Top-1. Using all 3,100 test responses, we resample image identities with replacement and apply each draw to every subject within a modality. We compute percentile intervals from 10,000 replicates while keeping the model, gallery, and subject cohort fixed. The intervals summarize variation over the evaluated test images.

\begin{table}[t]
\centering
\caption{Subject variability and conditional test-image uncertainty of full-gallery retrieval. SD is across subjects, and the 95\% interval is the image-cluster bootstrap interval for Top-1 at the fixed formal checkpoint. All accuracies and SDs are in percentage points.}
\label{tab:supp_retrieval_uncertainty}
\small\setlength{\tabcolsep}{8pt}
\begin{tabular}{lrrrrl}
\toprule
Modality & Subjects & Test images & Top-1 $\pm$ subject SD & Top-5 $\pm$ subject SD & Top-1 95\% interval \\
\midrule
EEG & 10 & 200 & $73.75\pm5.20$ & $94.40\pm2.22$ & $[70.70,76.80]$ \\
MEG & 4 & 200 & $35.63\pm21.18$ & $63.00\pm21.11$ & $[31.75,39.50]$ \\
fMRI & 3 & 100 & $55.00\pm9.64$ & $87.33\pm6.43$ & $[47.67,62.00]$ \\
\bottomrule
\end{tabular}
\end{table}

\Needspace{8\baselineskip}
\subsection{Single-Modality and Joint Semantic Learning}
\label{sec:supp_joint_learning}

We compare semantic models trained with a single modality and with all three modalities in Table~\ref{tab:supp_joint_control}. Joint semantic training improves Top-1 for EEG, MEG, and fMRI, increasing the mean from 54.0\% to 54.8\%. The consistent direction of the changes complements the main-paper component and backbone studies and supports the usefulness of shared semantic learning across heterogeneous neural inputs.

\begin{table}[t]
\centering
\caption{Full-gallery Top-1 retrieval accuracy (\%) under single-modality and three-modality shared semantic training. Mean denotes the arithmetic mean across the three modalities.}
\label{tab:supp_joint_control}
\small\setlength{\tabcolsep}{12pt}
\begin{tabular}{lcccc}
\toprule
Semantic training & EEG & MEG & fMRI & Mean \\
\midrule
Single-modality & 72.8 & 34.9 & 54.3 & 54.0 \\
Three-modality shared & \textbf{73.8} & \textbf{35.6} & \textbf{55.0} & \textbf{54.8} \\
\bottomrule
\end{tabular}
\end{table}

\FloatBarrier
\section{Semantic Representation Analysis}
\label{sec:supp_semantic}

\subsection{Semantic Organization of Brain Embeddings}
\label{sec:supp_umap}

\begin{figure}[!htbp]
\centering
\includegraphics[width=\linewidth]{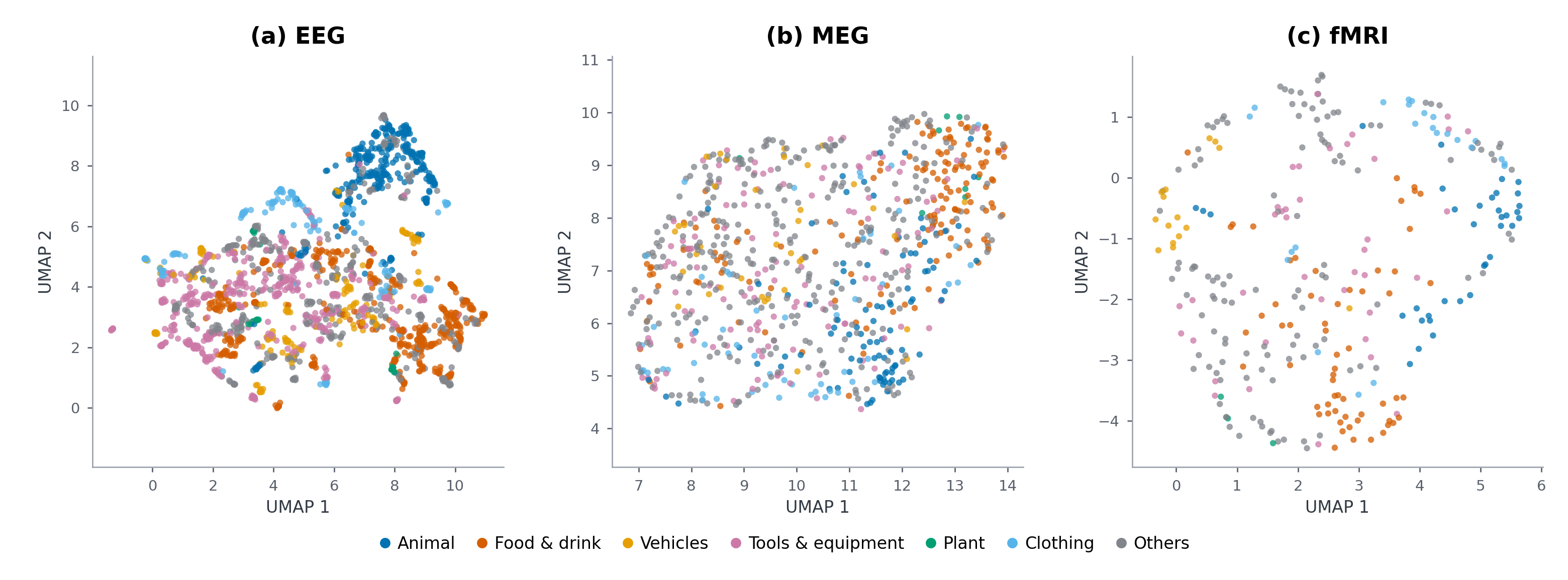}
\caption{\textbf{Semantic organization of learned brain embeddings.} Each point is a test subject--image response from (a) EEG, (b) MEG, or (c) fMRI, colored by the same THINGS semantic grouping. UMAP is fitted independently per modality with identical settings.}
\label{fig:supp_umap}
\end{figure}

We visualize the semantic organization of the final retrieval embeddings in Figure~\ref{fig:supp_umap}. Each point represents one subject's response to a test image, giving 2,000 EEG, 800 MEG, and 300 fMRI embeddings. The visualization includes every test subject and uses the complete model's final 1,024-dimensional output.

We fit UMAP~\cite{mcinnes2018umap} independently for each modality using cosine distance, 15 neighbors, minimum distance 0.1, and random state 42. Colors indicate seven groups derived from THINGS category metadata~\cite{hebart2023things}: Animal, Food \& drink, Vehicles, Tools \& equipment, Clothing, Plant, and Others. Missing or conflicting group assignments are included in Others. The maps provide a qualitative view of category-related neighborhoods and their overlap within each neural representation space.

\subsection{Semantic Ambiguity and Retrieval Refinement}
\label{sec:supp_ambiguity}

\begin{figure}[!htbp]
    \centering
    \includegraphics[width=0.96\linewidth]{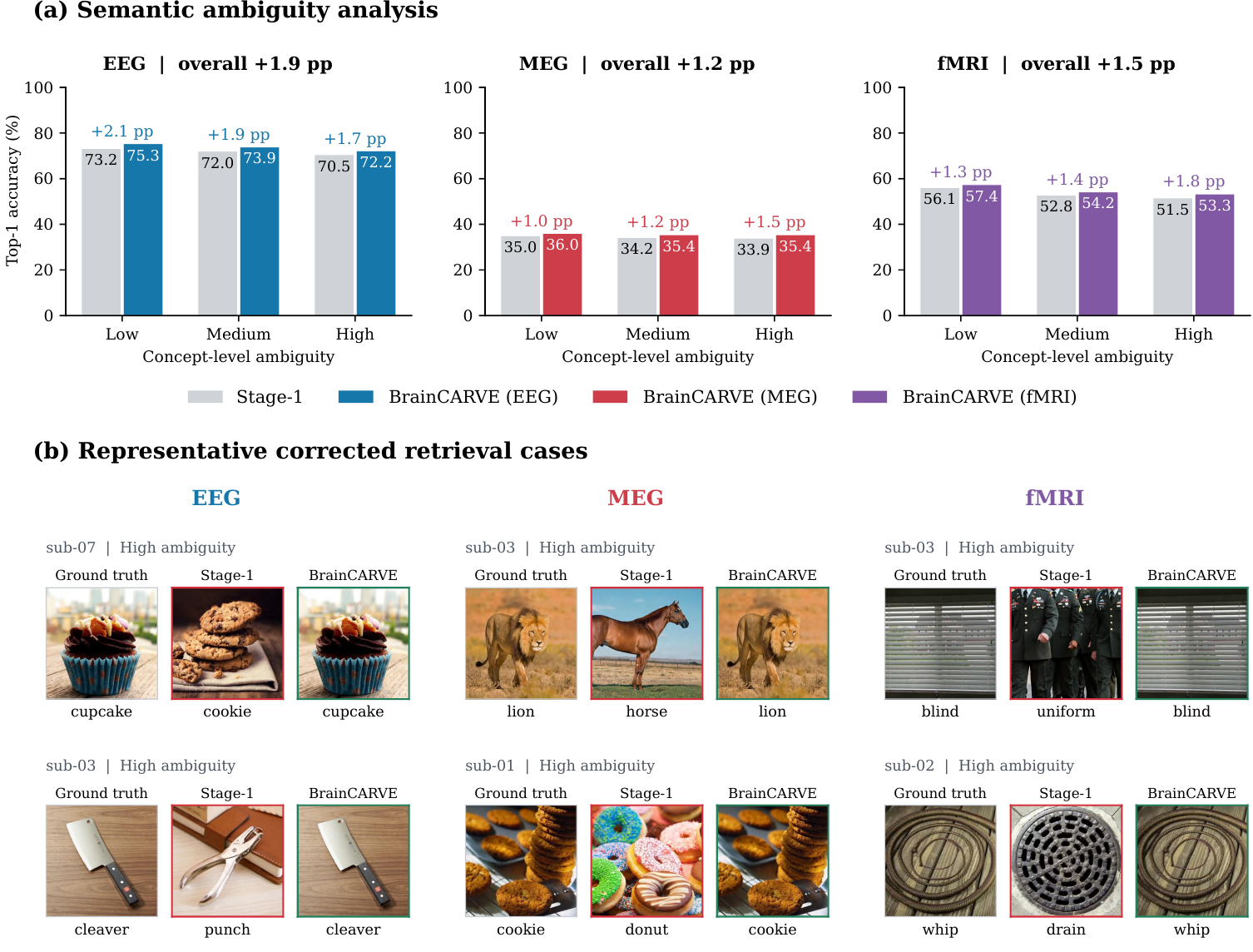}
    \caption{\textbf{Semantic ambiguity analysis of BrainCARVE.}
    (a) Top-1 retrieval accuracy across different levels of semantic ambiguity. (b) Representative cases where BrainCARVE corrects Stage~1 retrieval errors. Red and green borders indicate incorrect and correct predictions, respectively.}
    \label{fig:supp_disambiguation}
\end{figure}

To analyze semantic ambiguity, we compute the maximum CLIP text similarity between each test concept and the remaining concepts in the retrieval gallery~\cite{radford2021learning}. Test concepts are divided into low-, medium-, and high-ambiguity groups using the resulting similarity tertiles. Figure~\ref{fig:supp_disambiguation}(a) compares the Top-1 retrieval accuracy of Stage~1 and BrainCARVE across these groups. BrainCARVE consistently improves retrieval performance across all ambiguity levels and neural modalities. Figure~\ref{fig:supp_disambiguation}(b) further presents representative cases where BrainCARVE corrects Stage~1 retrieval errors, illustrating its ability to distinguish semantically related visual concepts.

\FloatBarrier
\section{Qualitative Visual Decoding Results}
\label{sec:supp_visual}

\subsection{Three-Task Visual Decoding}
\label{sec:supp_three_task}

\begin{figure}[H]
\centering
\includegraphics[width=\linewidth]{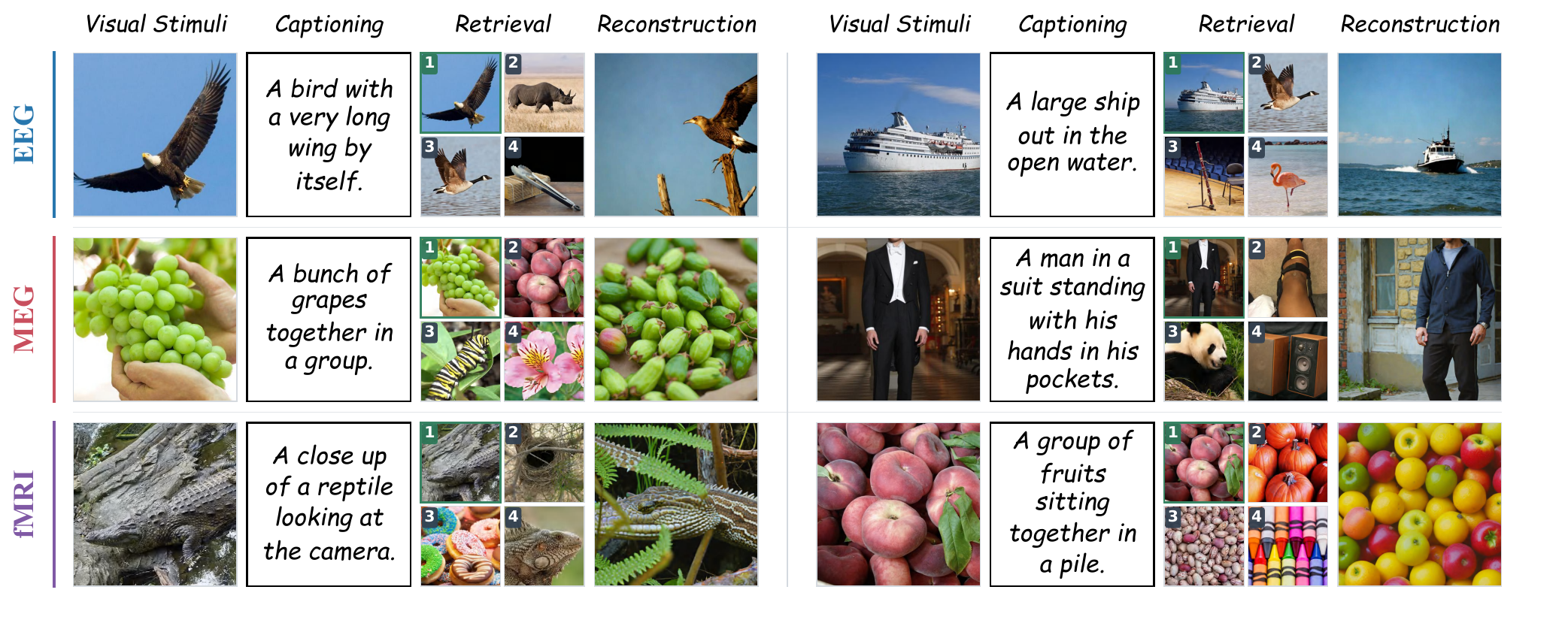}
\caption{\textbf{Three-task visual decoding examples.} Two selected cases per modality show the stimulus, generated caption, Top-4 retrievals, and reconstruction from the corresponding task models.}
\label{fig:supp_three_task}
\end{figure}

Figure~\ref{fig:supp_three_task} presents two examples per modality, with captions, Top-4 retrievals, and reconstructions generated from the same subject--stimulus pair by the corresponding task models. The examples cover animals, vehicles, food, and clothing. This arrangement allows semantic agreement across the language, ranked-image, and reconstructed-image outputs to be inspected directly. We select cases with correct Top-1 retrieval, accurate captions, and recognizable reconstructions, balancing category diversity through manual review.

\subsection{Reconstruction across Quality Levels}
\label{sec:supp_range}

\begin{figure}[H]
\centering
\includegraphics[width=\linewidth]{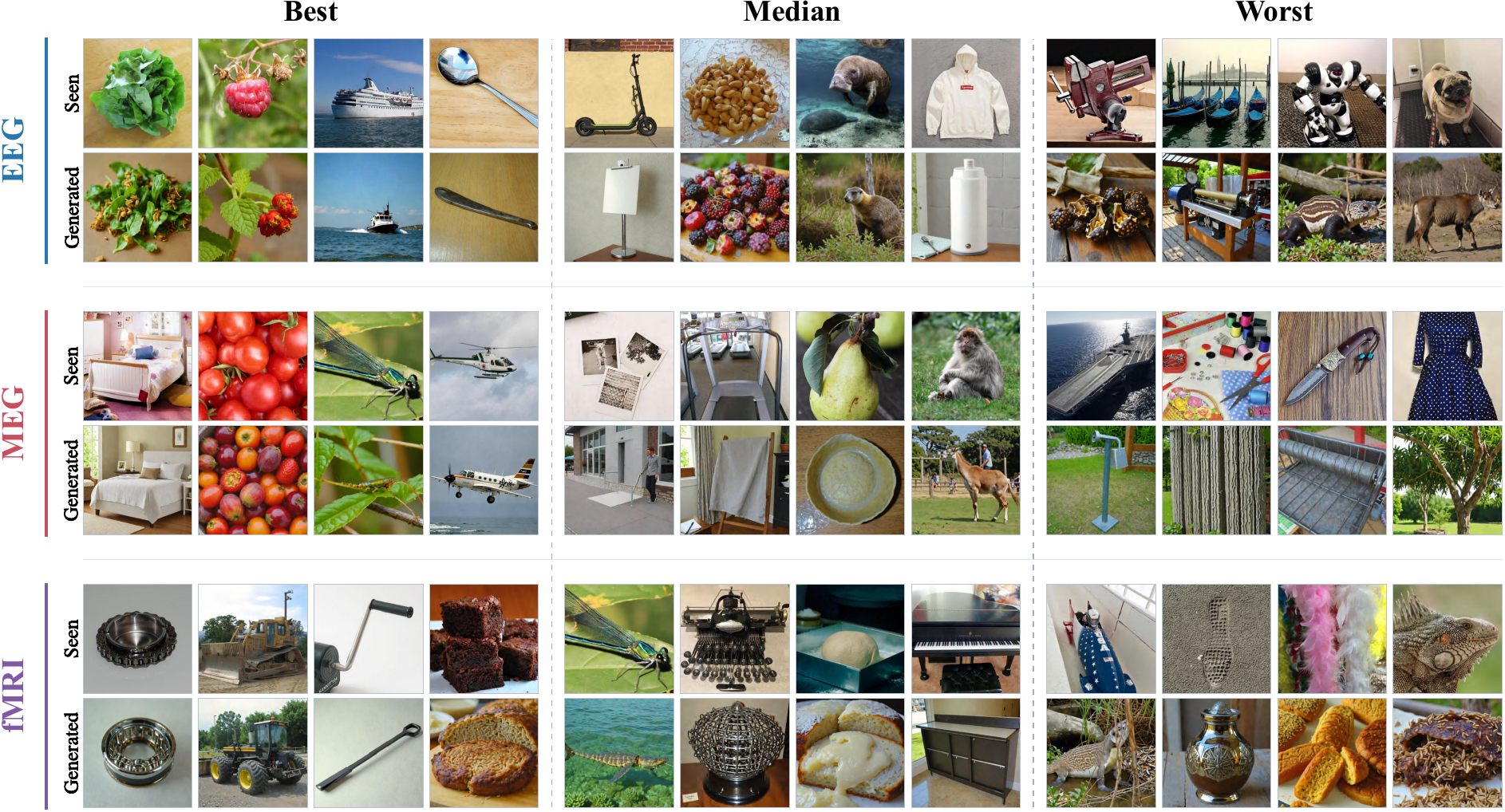}
\caption{\textbf{Reconstruction across quality levels.} Seen images are paired with reconstructions from the top 10\%, central 45--55\%, and bottom 10\% of the within-modality eight-metric ranking, labeled Best, Median, and Worst.}
\label{fig:supp_reconstruction_quality}
\end{figure}

Figure~\ref{fig:supp_reconstruction_quality} extends the qualitative evaluation across the reconstruction quality range. We rank examples by the mean percentile of all eight metrics, reversing the direction of EffNet-B and SwAV. Four diverse concepts per modality are selected from the top 10\%, central 45--55\%, and bottom 10\%, labeled Best, Median, and Worst. Body-part concepts and near-uniform images are omitted from illustration selection. The paired stimuli and reconstructions allow object identity, appearance, and scene detail to be compared across the three quality bands.

\FloatBarrier
\clearpage
\subsection{Reconstruction across Subjects}
\label{sec:supp_cross_subject}

\begin{figure}[!htbp]
\centering
\includegraphics[width=\linewidth,height=0.81\textheight,keepaspectratio]{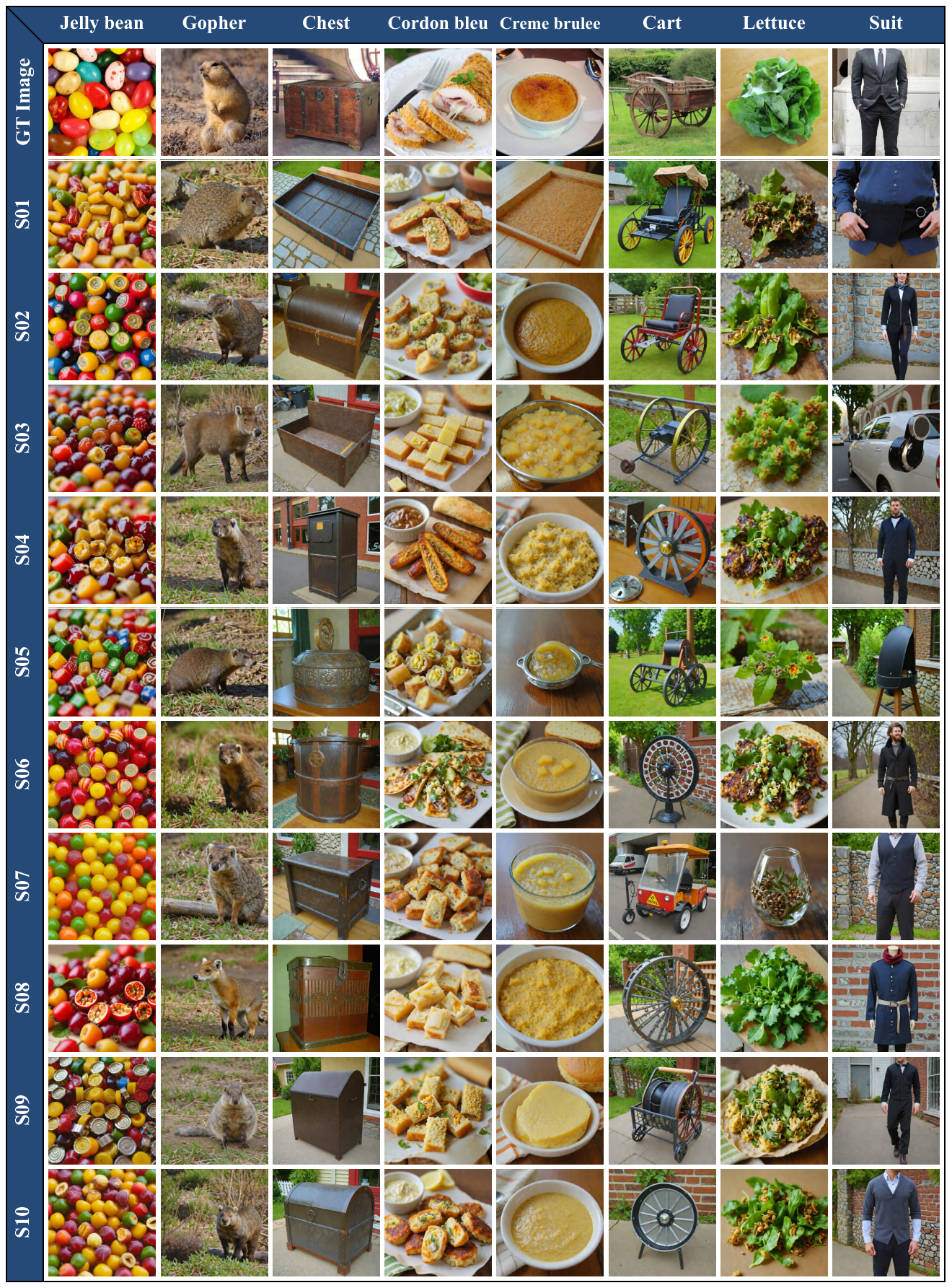}
\caption{\textbf{Reconstruction across THINGS-EEG subjects.} Eight selected stimuli are shown in the first row, followed by reconstructions for S01--S10. Stimulus identity is fixed within each column.}
\label{fig:supp_cross_eeg}
\end{figure}

\begin{figure}[!htbp]
\centering
\includegraphics[width=0.90\linewidth]{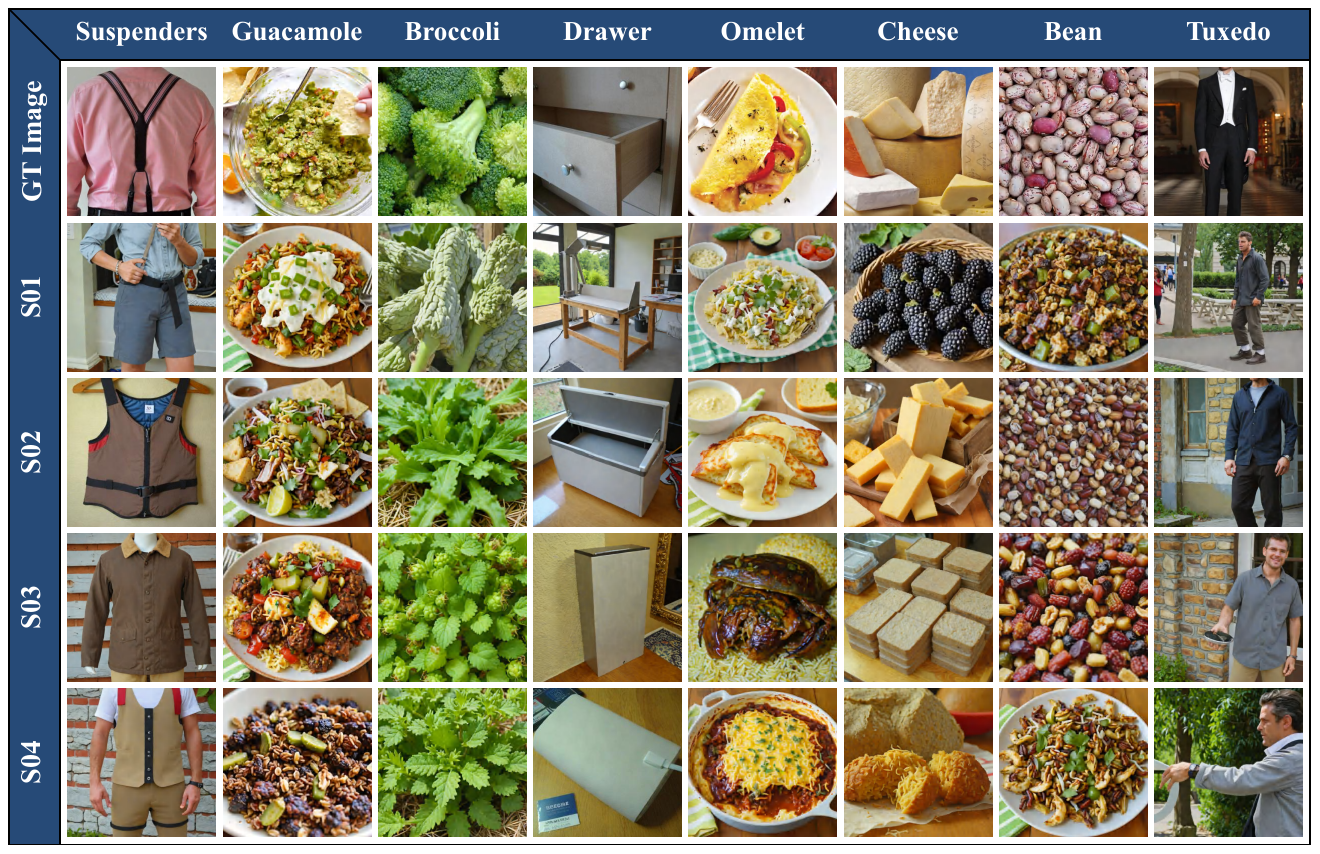}
\caption{\textbf{Reconstruction across all THINGS-MEG subjects.} Eight fixed stimuli and corresponding outputs for S01--S04, using the same generation settings across subjects.}
\label{fig:supp_cross_meg}
\end{figure}

\begin{figure}[!htbp]
\centering
\includegraphics[width=0.90\linewidth]{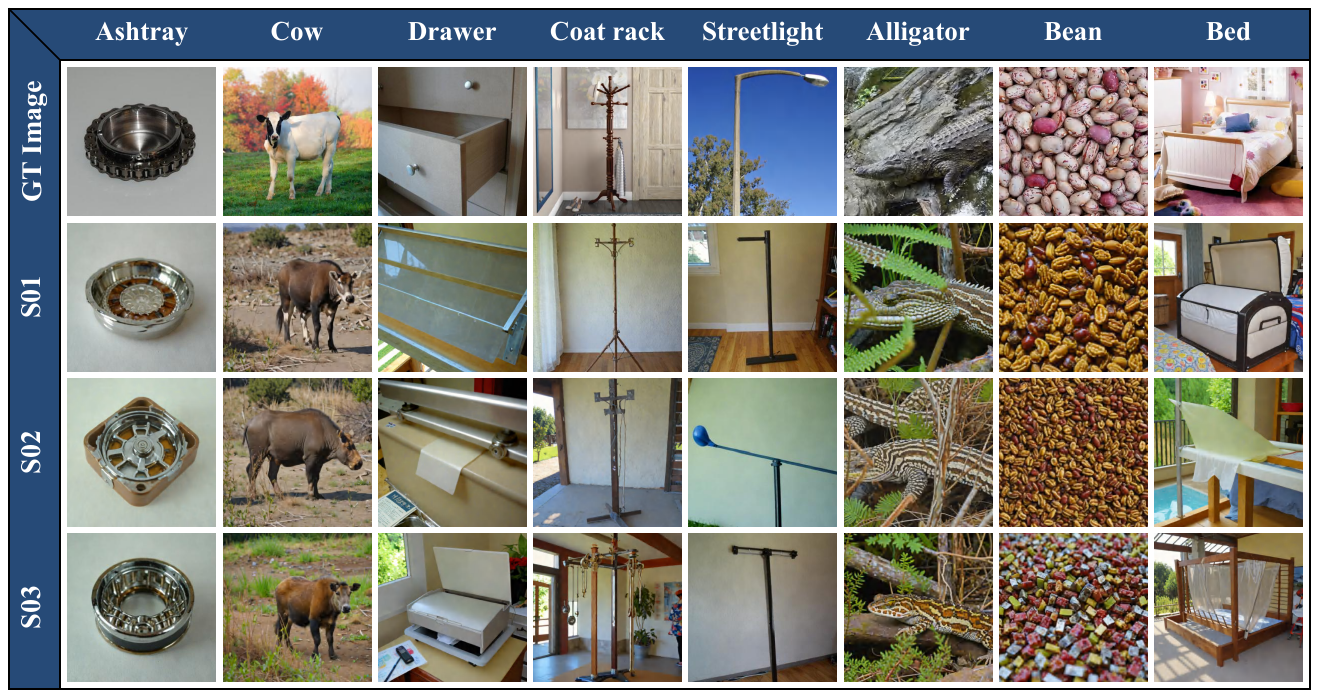}
\caption{\textbf{Reconstruction across all THINGS-fMRI subjects.} Eight fixed stimuli and corresponding outputs for S01--S03. Ground-truth identity is held constant within each column.}
\label{fig:supp_cross_fmri}
\end{figure}

To examine reconstruction across individuals, Figures~\ref{fig:supp_cross_eeg}--\ref{fig:supp_cross_fmri} show eight stimuli per modality with outputs from every subject: ten for EEG, four for MEG, and three for fMRI. Each column fixes the stimulus, and each row corresponds to one subject. We select stimuli using across-subject mean and lower-quartile quality, target--reconstruction CLIP similarity, and between-subject reconstruction similarity, followed by review for semantic clarity and diversity. With generation settings held constant, the grids provide a direct comparison of reconstructed object content across subjects.

\FloatBarrier

\end{document}